\pdfoutput=1
\documentclass[10pt,twocolumn,letterpaper]{m3ailpreprint}
\usepackage{array}
\usepackage{tabularx}
\usepackage{stfloats}
\usepackage{textcomp}
\usepackage{enumitem}

\definecolor{LinkBlue}{RGB}{25,88,166}
\definecolor{LinkPurple}{RGB}{150,0,80}
\renewcommand{\subparagraph}[1]{\smallskip\noindent\textbf{\underline{#1.}}}

\DeclareMathOperator*{\argmax}{arg\,max}

\usepackage[edges]{forest}
\usetikzlibrary{arrows.meta,calc}
\definecolor{c1}{HTML}{F7D7D9}
\definecolor{c2}{HTML}{DCEBCC}
\definecolor{c3}{HTML}{F8E8B8}
\definecolor{c4}{HTML}{D95C65}
\definecolor{c5}{HTML}{6F9E57}
\definecolor{c6}{HTML}{C28B20}
\definecolor{c7}{HTML}{D9DEE3}
\newcommand{\taxpaper}[2]{%
  \mbox{\hyperlink{cite.#2}{\textcolor{LinkBlue}{#1}}%
  \,\textcolor{LinkBlue}{\cite{#2}}}}

\begin{document}

\newcommand{\paperTitle}{Do Concept Bottlenecks See What They Say? Auditing Concept Faithfulness Beyond Accuracy}
\newcommand{\paperAffiliation}{School of Intelligence Science and Engineering, Harbin Institute of Technology (Shenzhen), Shenzhen, China}
\newcommand{\paperAuthors}{%
  \paperAuthor{Di Yan}{yandi@stu.hit.edu.cn}\paperAuthorSeparator
  \paperCorrespondingAuthor{Qiang Huang}{huangqiang@hit.edu.cn}\paperAuthorSeparator
  \paperAuthor{Delong Zhao}{zhaodelong@stu.hit.edu.cn}\paperAuthorSeparator
  \paperCorrespondingAuthor{Jun Yu}{yujun@hit.edu.cn}}

\title{\paperTitle}

\ifdefined\mymaketitle
  \newcommand{\paperAuthorSeparator}{}
  \newcommand{\paperAuthor}[2]{\author{#1}}
  \newcommand{\paperCorrespondingAuthor}[2]{\author[\dagger]{#1}}
  \paperAuthors
  \affiliation{\paperAffiliation}
  \contribution{$^\dagger$Corresponding authors: Qiang Huang and Jun Yu.}
  \checkdata[Email]{\email{\{yandi,zhaodelong\}@stu.hit.edu.cn}, \email{\{huangqiang,yujun\}@hit.edu.cn}}
  \hypersetup{pdftitle={\paperTitle},pdfauthor={Di Yan, Qiang Huang, Delong Zhao, Jun Yu}}
\else
  \newcommand{\paperAuthorSeparator}{\noexpand\and}
  \newcommand{\paperAuthor}[2]{#1\noexpand\affiliation{\paperAffiliation}\noexpand\email{#2}}
  \newcommand{\paperCorrespondingAuthor}[2]{\paperAuthor{#1}{#2}\noexpand\thanks{Corresponding author.}}
  \edef\paperAuthorBlock{\noexpand\author{\paperAuthors}}
  \paperAuthorBlock
  \date{}
\fi

\newcommand{\paperAbstract}{%
Concept Bottleneck Models (CBMs) route predictions through human-readable concepts, allowing users to inspect and correct a classifier's decisions.
Progress, however, is judged mainly by classification accuracy, leaving how faithfully concept responses track their named visual evidence less systematically evaluated.
We present \textbf{CBMBench}, which compares 16 CBMs and 2 predictive references across 18 datasets spanning three annotation levels.
Using CLIP ViT-L/14, we assess predictive utility and trace the scalar responses used for classification to evaluate concept-label agreement, visual evidence, and downstream use. 
Spatial evaluation spans five region-annotated datasets, including our new North American Birds (NAB) dataset with 1,400,771 automatically generated masks for 3,580 visual concepts across 200,039 images of 659 species.
Area-Calibrated Relevance Concentration (ACRC) compares a named region's share of attribution and image area. Concept Erasure Specificity (CES) measures how far the target-erased response falls below the mean for matched same-image control erasures, relative to control variability.
Extensive experiments show that mask-supervised CBMs lead in localization and erasure specificity on all five region-annotated datasets. 
For models trained on per-image concept targets, control erasure lowers responses nearly as often as target erasure. 
Attribution can highlight the named region even when erasing matched controls suppresses the response more strongly. 
Accurate CBMs can assign little attribution to named regions, and selecting models by accuracy alone can weaken concept-label agreement.
These findings inform recommendations for choosing CBMs by available supervision and intended use, training and selecting concept layers, and auditing visual evidence alongside accuracy.
}

\newcommand{\paperKeywords}{Concept Bottleneck Models, Interpretable AI, Concept Localization, Concept Erasure.}
\ifdefined\mymaketitle
  \abstract{\paperAbstract}
  \checkdata[Keywords]{\paperKeywords}
\else
  \begin{abstract}
    \paperAbstract
  \end{abstract}
\fi

\maketitle

\section{Introduction}
\label{sec:introduction}

\begin{figure}[!t]
\centering
\includegraphics[width=0.99\columnwidth]{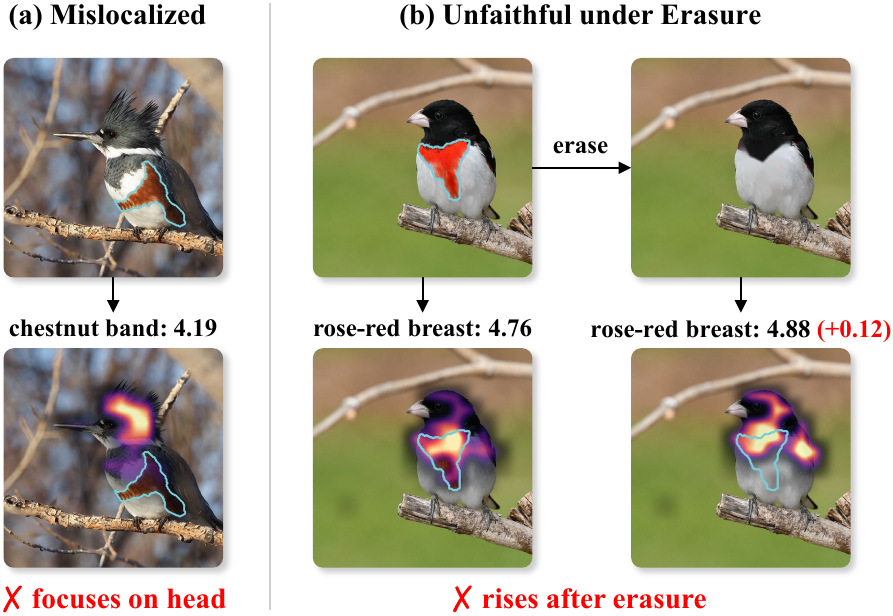}
\caption{\textbf{Two visual concept grounding failures in Sequential CBM~\cite{koh2020concept}.}
Each column shows the input, concept logit, and Grad-CAM map (top to bottom). 
Cyan contours mark annotated regions.
\textbf{(a)} Despite a high \emph{chestnut band} logit (4.19), attribution peaks on the head. 
\textbf{(b)} Attribution overlaps the \emph{rose-red breast}, yet erasing it raises the logit from 4.76 to 4.88 rather than lowering it.}
\label{fig:teaser}
\end{figure}

A concept bottleneck model (CBM) classifies an image from responses to named visual concepts such as \emph{red crown} or \emph{striped wing}~\cite{koh2020concept}.
Because the classifier receives only these responses, users can inspect which concepts contribute to the prediction or correct a concept score and recompute the prediction~\cite{koh2020concept, chauhan2023interactive, zarlenga2023learning}.
Interpreting a response as visual evidence for a decision assumes that it tracks the visual property its name denotes.

CBMs differ in how they connect a visual property to a concept response.
Supervised approaches learn from per-image attribute labels~\cite{koh2020concept} and extend the bottleneck with concept embeddings~\cite{zarlenga2022concept, zarlenga2023learning}, probabilistic or stochastic states~\cite{kim2023probabilistic, vandenhirtz2024stochastic}, or constraints on what each concept channel encodes~\cite{almudevar2026never, galliamov2026cibm}.
To reduce annotation costs, language models can propose vocabularies that Vision-Language Models (VLMs) score by image-text similarity~\cite{yang2023language, yan2023learning, he2025v2c}. 
Other approaches train predictors on vision--language concept scores~\cite{oikarinen2023label, du2026flexible, tapli2026rethinking} or generated concept labels~\cite{srivastava2024vlg, zhao2026partially}, while post-hoc and discovery methods derive concepts from existing representations~\cite{yuksekgonul2023post, rao2024discover, schrodi2025selective}.
A complementary line incorporates spatial structure through part prototypes~\cite{huang2024concept, colamonaco2026prototype}, spatial concept maps~\cite{panousis2024coarse, benou2025show, zhang2026slcbm}, object-centric bottlenecks~\cite{steinmann2025object}, or region-aligned evidence maps~\cite{yan2026eacbm}.
Some CBMs now approach the accuracy of classifiers trained directly on visual features without manual concept labels.

Evaluation still emphasizes class accuracy, often supplemented by concept-label agreement, bottleneck size, gains from concept correction, or qualitative examples.
Even a correctly predicted concept can draw on cues outside its location~\cite{raman2025localities}. Concept channels can also encode class information beyond their named properties~\cite{mahinpei2021promises, margeloiu2021concept, havasi2022addressing}, and their explanations can diverge from the model's computation~\cite{kumar2026measuring, schmalwasser2026faithfulness}.
Figure~\ref{fig:teaser} motivates two complementary questions. Where does attribution concentrate for a given concept response, and does erasing the named region selectively suppress that same response? Answering these questions at scale and across CBM families presents three main challenges.
\begin{itemize}[left=1pt,nolistsep] %
  \item \textbf{Comparing evidence across CBM families.} 
  Existing benchmarks examine distribution shift~\cite{bader2025sub} or foundation-model backbones~\cite{debole2026foundation}, while studies of concept evidence use method-specific protocols. A common evaluation must trace the score each classifier uses, whether an image-text similarity, attribute logit, or pooled spatial response.

  \item \textbf{Isolating evidence specific to the named region.} 
  Even uniform attribution assigns more relevance to larger regions. Likewise, erasing another part of the same object can lower a concept response. Both the attribution inside a region and the response change after its removal therefore need an appropriate reference to be interpretable.

  \item \textbf{Evaluating fine-grained concepts at scale.} 
  Object and part annotations provide useful spatial references~\cite{ramanathan2023paco, chen2014detect}, but a wing mask can include both a white patch and the surrounding unmarked feathers. Evaluating concepts such as \emph{white wing patch} or \emph{barred back} requires regions that identify the markings themselves, not whole parts.
\end{itemize}

We introduce \textbf{CBMBench} to test whether the concept responses used for classification track the visual properties they name (Figure~\ref{fig:benchmark_overview}).
Using shared splits and CLIP ViT-L/14, we compare 16 CBMs (eight annotation-free and eight annotation-based) with two predictive references, a linear probe and a classifier on frozen image-text similarities. Of the 18 datasets, ten provide class labels only, three add concept labels, and five, including our new \textbf{North American Birds (NAB)} dataset, also provide concept-region masks.
Three tasks and ten metrics assess predictive utility and concept evidence. We evaluate image classification on all datasets and concept-label agreement where labels exist. 
On region-annotated images, we measure localization, where attribution for a scalar concept response concentrates, and erasure specificity, whether erasing the named region lowers that response more than independently erasing matched same-image controls.
Further analyses test whether concept correction improves predictions, whether the strongest contributing concepts are annotated as present, and whether concept evidence helps detect classification errors.

Annotation-free CBMs can match linear-probe accuracy, yet accuracy is a poor guide to concept evidence.
Accurate CBMs can show weak localization, and selecting by accuracy alone can degrade concept-label agreement.
Concept evidence instead depends on how concept responses are supervised.
CBMs trained with concept-region masks lead in both localization and erasure specificity, whereas for most CBMs trained on per-image concept labels or scores, erasing matched controls lowers responses nearly as often as erasing the named region.
In summary, our main contributions are threefold:
\begin{itemize}[left=1pt,nolistsep] %
  \item \textbf{A common benchmark for predictive utility and concept evidence.} 
  CBMBench compares different bottleneck architectures by tracing the scalar responses each classifier actually uses while preserving each method's concept construction, training objective, and classifier. The results guide the choice, design, and evaluation of CBMs according to available supervision and intended use.

  \item \textbf{Two metrics for localization and erasure specificity.} 
  To quantify the behaviors depicted in Figure~\ref{fig:teaser}, Area-Calibrated Relevance Concentration (ACRC) compares a named region's shares of attribution and image area. 
  Concept Erasure Specificity (CES) measures how far the target-erased response falls below the mean for matched same-image control erasures, relative to the variability of the control changes within the image.

  \item \textbf{Fine-grained concept regions at scale.} 
  NAB links 3,580 field-guide concepts to 200,039 images of 659 North American bird species. Refined segmentation queries and multimodal verification of sampled candidates yield 1,400,771 automatically generated concept-region masks, enabling localization and erasure tests on individual attributes and markings alongside species recognition.
\end{itemize}

The rest of this paper is organized as follows: 
Section~\ref{sec:preliminaries} defines the CBM interface and benchmark scope. 
Section~\ref{sec:cbmbench} presents the datasets, methods, tasks, and metrics. 
Section~\ref{sec:expt} reports the experiments, including method rankings and robustness analyses. Section~\ref{sec:recommendations} gives practical recommendations, and Section~\ref{sec:conclusion} concludes this work. 

\section{Preliminaries}
\label{sec:preliminaries}

\paragraph{Problem Definition}
Let \(\mathcal{D}=\{(\bm{x}_i,y_i)\}_{i=1}^{n}\) be an image-classification dataset, where \(\bm{x}_i\in\mathcal{X}\) and \(y_i\in\mathcal{Y}\).
Given a concept vocabulary \(\mathcal{C}=\{c_1,\cdots,c_m\}\), a CBM follows:
\begin{displaymath}
  \bm{x}
  \xrightarrow{\ \bm{\phi}\ }
  \bm{h}
  \xrightarrow{\ \bm{g}\ }
  \bm{z}
  \xrightarrow{\ \bm{f}\ }
  \hat{y},
\end{displaymath}
where \(\bm{\phi}\) encodes the image into a representation \(\bm{h}\), \(\bm{g}\) produces concept responses \(\bm{z}\in\mathbb{R}^{m}\), and \(\bm{f}\) predicts the class from them.
Each coordinate \(z_c \in \bm{z}\) corresponds to the named visual concept \(c\), allowing the concept-to-label mapping to show how concept responses contribute to recognition.

The concept mapping \(\bm{g}\) may use image--text similarities, projections onto concept directions, supervised predictors, or aggregated spatial responses.
We denote by \(z_{i,c}=z_c(\bm{x}_i)\) the final scalar response supplied to the classifier; it need not be probabilistic, and its scale may be method-specific.
Concept labels indicate whether an image or class is associated with a property, whereas spatial annotations identify its visible evidence.
For an annotated positive pair \((i,c)\), let \(\mathcal{R}_{i,c}\subseteq\Omega\) denote this evidence region in the encoder's transformed image domain.
An attribution map characterizes the spatial support for \(z_{i,c}\), while recomputing \(z_{i,c}\) after erasing \(\mathcal{R}_{i,c}\) measures its sensitivity to removing the named evidence.
CBMBench combines these observations to assess whether prediction-time concept responses align with the visual meanings stated by their names.

\paragraph{Benchmark Scope}
CBMBench evaluates image-classification CBMs that predict solely from a vector of concept responses. At evaluation, each concept must have a specified textual meaning and an accessible scalar response that can be recomputed by rerunning the full image-to-concept mapping after an image intervention.
This common interface allows methods to differ in architecture, concept acquisition, representation learning, spatial aggregation, and concept-to-label mapping.
This scope excludes models with unnamed bottleneck variables, structured states lacking a comparable scalar per concept, or residual image features that bypass the bottleneck. 
For reproducibility, we include only methods whose released code and resources expose the required responses and support their recomputation.

The available supervision determines the applicable evaluations.
Without concept annotations, methods follow their published concept-acquisition procedures. With concept labels, they start from the dataset vocabulary, retain their own concept selection, objectives, and concept-to-label mapping, and use labels only as required.
We evaluate classification on all datasets and concept-label agreement wherever labels exist. Where visible concept regions are annotated, localization measures each concept response's spatial support, and erasure measures its sensitivity to removing the named region. Mask-supervised methods train and run only on these datasets. All other methods use masks solely for localization and erasure tests.

\section{CBMBench}
\label{sec:cbmbench}

\begin{figure*}[!t]
\centering
\includegraphics[width=1.0\textwidth]{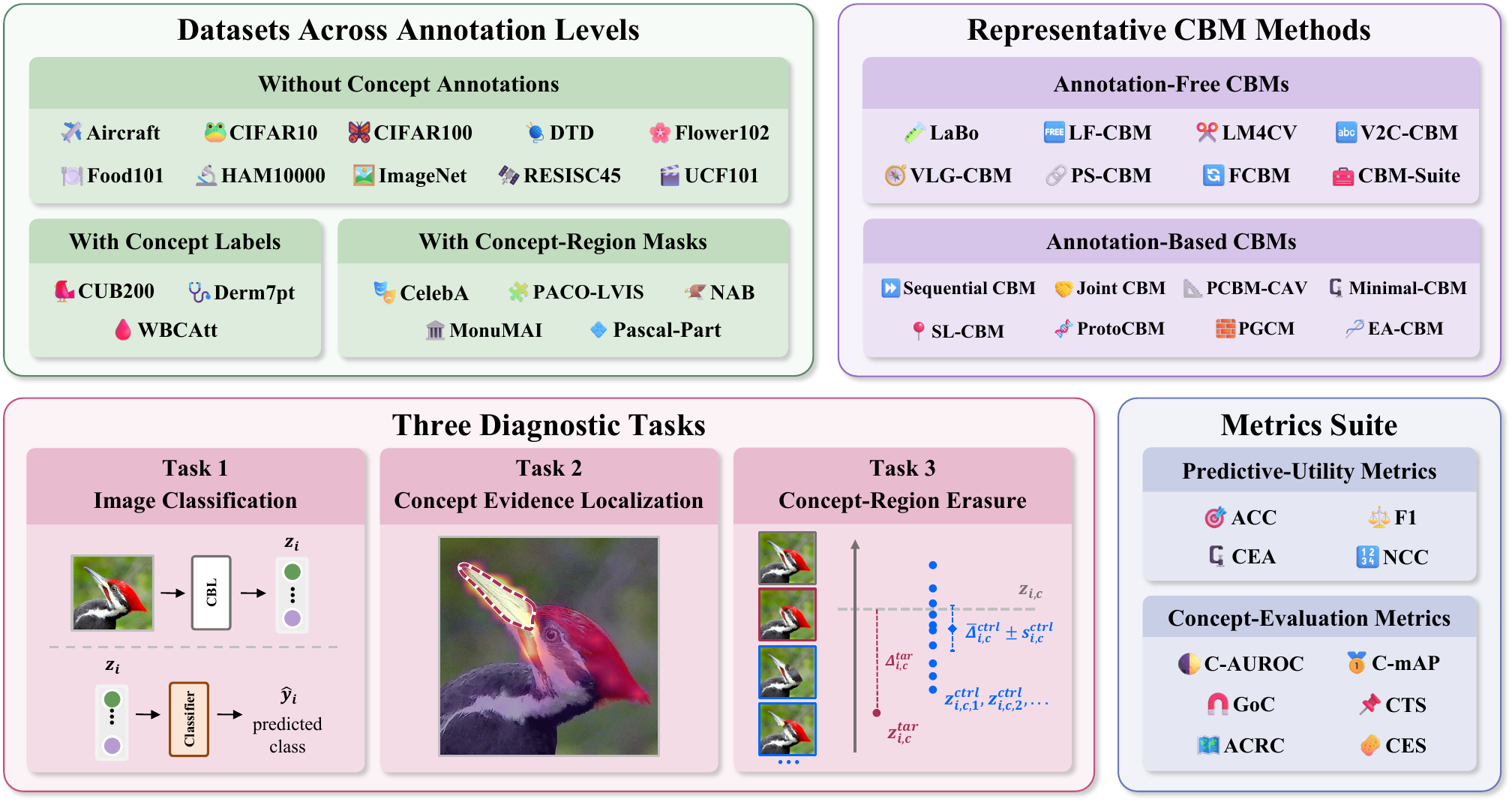}
\vspace{-1.5em}
\caption{\textbf{Overview of CBMBench.} 
The upper panels group datasets by annotation level (class labels only, concept labels, or concept-region masks) and representative CBMs by required concept supervision. The lower-left panel shows three diagnostic tasks spanning image classification, concept evidence localization, and concept-region erasure. The lower-right panel describes the metrics for predictive utility and concept evidence.} 
\label{fig:benchmark_overview}
\vspace{-0.5em}
\end{figure*}

CBMBench tests whether concept responses used for classification track the visual properties they name. 
We compare 16 CBMs and two predictive references across 18 datasets at three annotation levels using ten metrics for image classification, evidence localization, and concept-region erasure (Figure~\ref{fig:benchmark_overview}).
Upon acceptance, we will release the evaluation code and benchmark datasets, including NAB, for testing new CBMs under the same protocol (Appendix~\ref{sec:appendix:release}).

\begin{figure*}[t]
\centering
\includegraphics[width=1.0\textwidth]{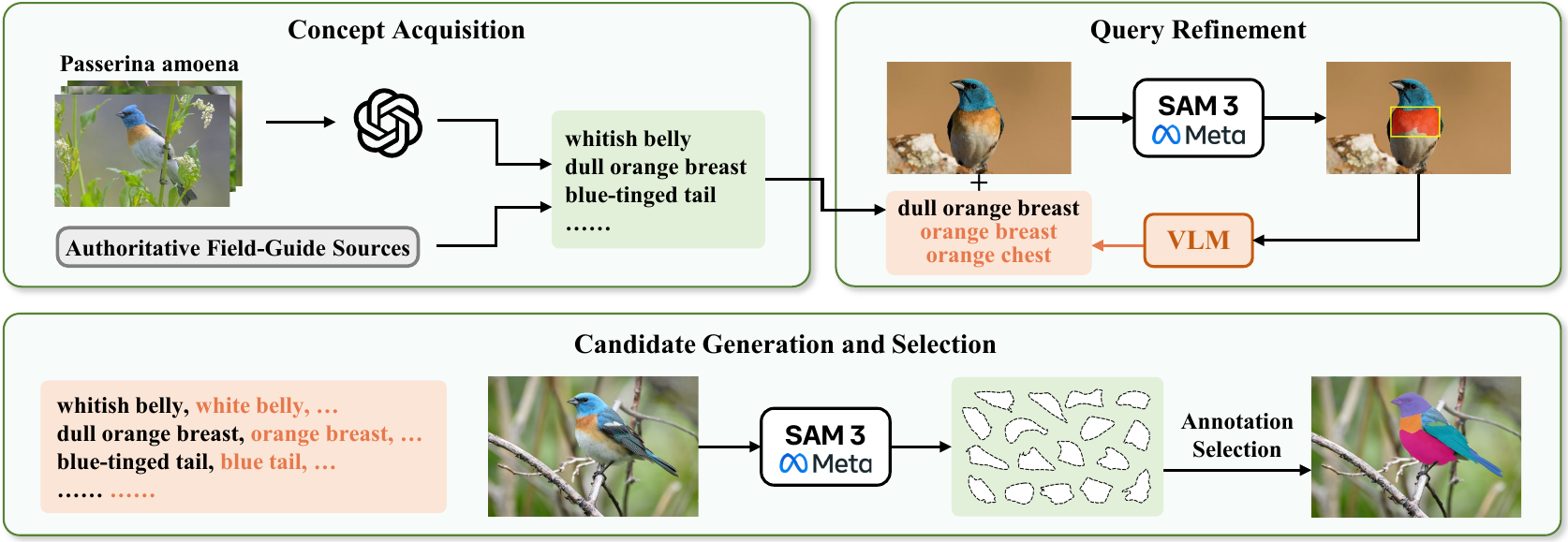}
\vspace{-1.75em}
\caption{\textbf{NAB dataset construction pipeline.} 
Concept Acquisition (upper left) derives the concept vocabulary from authoritative field-guide descriptions. 
Query Refinement (upper right) uses SAM~3 predictions and multimodal feedback~\cite{carion2025sam3segmentconcepts} to adapt segmentation queries while preserving the original concept labels. Candidate Generation and Selection (bottom) applies the refined queries and selects the retained concept-region annotations.}
\label{fig:nabirds659_construction}
\vspace{-0.25em}
\end{figure*}

\subsection{Datasets Across Three Annotation Levels}
\label{sec:cbmbench:datasets}

The eighteen datasets span three annotation regimes selected to support progressively stronger tests of a concept bottleneck.
All use fixed training, validation, and test partitions.
Table \ref{tab:datasets} summarizes their domains and sizes by annotation level.

\begin{table}[!t]
\centering
\small
\setlength{\tabcolsep}{5pt}
\renewcommand{\arraystretch}{1.15}
\caption{\textbf{CBMBench dataset domains and sizes.} 
We count images across all splits, using sampled video frames for UCF101 and object crops for PACO-LVIS and \mbox{Pascal-Part}. Each of the 96 CelebA classes corresponds to one combination of eight binary facial attribute values.}
\label{tab:datasets}
\vspace{-0.5em}
\resizebox{1.0\columnwidth}{!}{
\begin{tabular}{llrr}
  \toprule
  \textbf{Dataset} & \textbf{Domain} & \textbf{\# Classes} & \textbf{\# Images} \\
  \midrule
  \rowcolor{black!7}\multicolumn{4}{l}{\textbf{Dataset without Concept Annotations}} \\
  \textbf{Aircraft} & Aircraft recognition & 100 & 10,000 \\
  \textbf{CIFAR10} & General objects & 10 & 60,000 \\
  \textbf{CIFAR100} & General objects & 100 & 60,000 \\
  \textbf{DTD} & Textures & 47 & 5,640 \\
  \textbf{Flower102} & Flowers & 102 & 8,189 \\
  \textbf{Food101} & Food & 101 & 101,000 \\
  \textbf{HAM10000} & Skin lesions & 7 & 10,015 \\
  \textbf{ImageNet} & General objects & 1,000 & 1,331,167 \\
  \textbf{RESISC45} & Remote-sensing scenes & 45 & 31,500 \\
  \textbf{UCF101} & Human actions & 101 & 13,320 \\
  \midrule
  \rowcolor{black!7}\multicolumn{4}{l}{\textbf{Dataset with Concept Labels}} \\
  \textbf{CUB200} & Bird species & 200 & 11,788 \\
  \textbf{Derm7pt} & Skin lesions & 5 & 1,011 \\
  \textbf{WBCAtt} & White blood cells & 5 & 10,298 \\
  \midrule
  \rowcolor{black!7}\multicolumn{4}{l}{\textbf{Dataset with Concept-Region Masks}} \\
  \textbf{CelebA} & Face-attribute patterns & 96 & 29,449 \\
  \textbf{MonuMAI} & Architectural styles & 4 & 1,514 \\
  \textbf{PACO-LVIS} & Objects and parts & 37 & 17,689 \\
  \textbf{Pascal-Part} & Objects and parts & 12 & 11,626 \\
  \textbf{NAB} & Bird species & 659 & 200,039 \\
  \bottomrule
\end{tabular}}
\end{table}

\paragraph{Datasets without Concept Annotations}
Without a shared concept vocabulary, methods follow their published acquisition procedures on ten image-classification datasets spanning fine-grained recognition, common objects, textures, food, medical imaging, remote sensing, and human actions.
\begin{itemize}[left=1pt,nolistsep] %
  \item \textbf{D1: Aircraft.} 
  FGVC-Aircraft contains aircraft photographs labeled by one hundred fine-grained variants from 30 manufacturers~\cite{maji2013fine}.

  \item \textbf{D2: CIFAR10.}
  CIFAR10 contains low-resolution natural images from ten common object categories such as cats and trucks~\cite{krizhevsky2009learning}.

  \item \textbf{D3: CIFAR100.}
  CIFAR100 extends the same image format to one hundred finer-grained classes in twenty superclasses~\cite{krizhevsky2009learning}.

  \item \textbf{D4: DTD.}
  The Describable Textures Dataset (DTD) contains forty-seven human-describable texture categories~\cite{cimpoi2014describing}.

  \item \textbf{D5: Flower102.}
  Flowers-102 contains 102 fine-grained flower categories characterized by shape, color, and petal structure~\cite{nilsback2008automated}.

  \item \textbf{D6: Food101.}
  Food-101 contains 101 food categories with substantial visual variation~\cite{bossard2014food}.

  \item \textbf{D7: HAM10000.}
  HAM10000 contains dermatoscopic images from seven diagnostic categories of pigmented skin lesions~\cite{tschandl2018ham10000}.

  \item \textbf{D8: ImageNet.}
  ImageNet-1K provides large-scale recognition across one thousand object categories with over a million images~\cite{deng2009imagenet}.

  \item \textbf{D9: RESISC45.}
  NWPU-RESISC45 contains remote-sensing images from forty-five scene categories such as airports and forests~\cite{cheng2017remote}.

  \item \textbf{D10: UCF101.}
  UCF101 contains 101 human-action categories represented by frames sampled from YouTube videos~\cite{soomro2012ucf101}.
\end{itemize}

Only images, class labels, and class names are provided; each method therefore follows its published concept-acquisition procedure.

\paragraph{Datasets with Concept Labels}
These datasets provide fixed vocabularies for comparing concept responses directly with concept labels in fine-grained recognition and medical imaging.
\begin{itemize}[left=1pt,nolistsep] %
  \item \textbf{D11: CUB200.}
  CUB-200 contains two hundred bird species and 312 visual attributes with image-level presence and annotation-certainty labels~\cite{wah2011caltech}.

  \item \textbf{D12: Derm7pt.}
  Derm7pt pairs 5 diagnostic classes with 19 binary coordinates derived from the 7-point clinical checklist~\cite{Kawahara2018-7pt}.

  \item \textbf{D13: WBCAtt.}
  WBCAtt provides 5 white-blood-cell classes and 31 binary morphological attribute-value coordinates per image~\cite{tsutsui2023wbcatt}.
\end{itemize}

\begin{figure*}[t]
\centering
\includegraphics[width=0.98\textwidth]{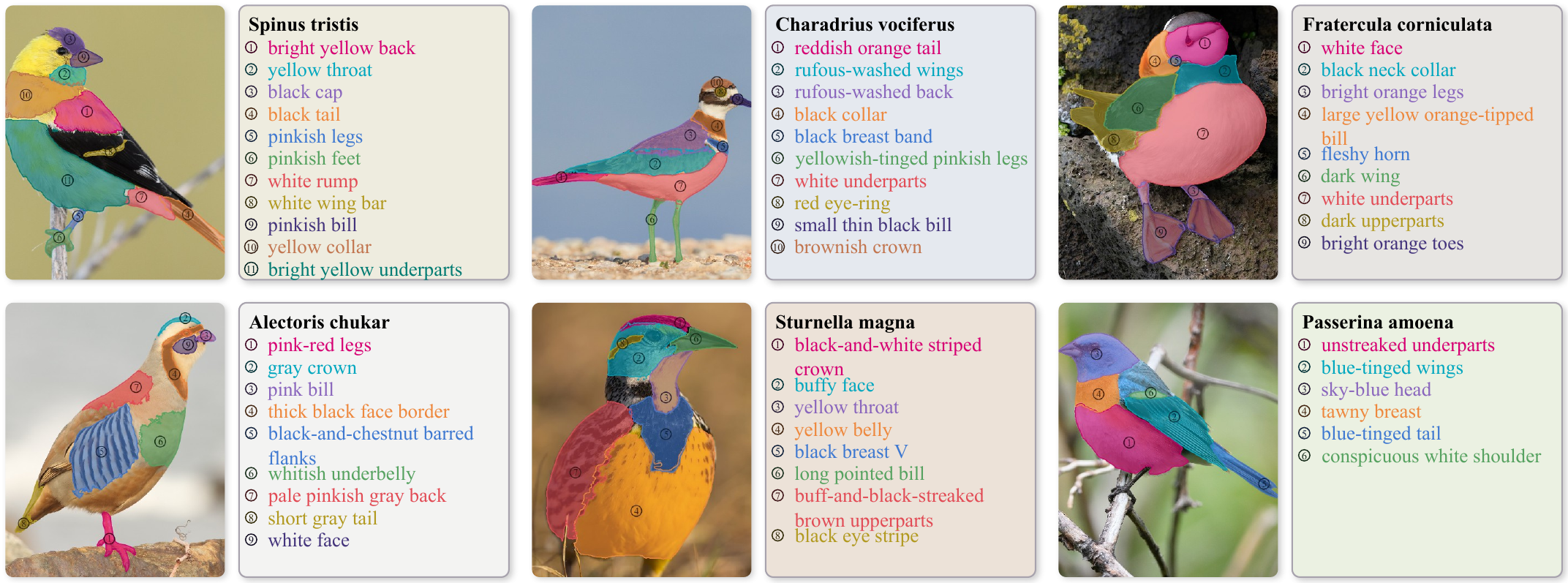}
\vspace{-0.5em}
\caption{\textbf{NAB annotation examples.}
Six bird images list species names and concepts linked to region masks by number and color. The masks are generated automatically by the NAB pipeline in Section~\ref{sec:cbmbench:datasets}.}
\label{fig:nab_annotation_examples}
\vspace{-0.25em}
\end{figure*}

\paragraph{Datasets with Concept-Region Masks}
These five datasets spatially annotate facial attributes, architectural elements, common-object parts, and fine-grained bird plumage, enabling evidence localization and erasure tests across diverse concept meanings, region geometries, and annotation sources.
\begin{itemize}[left=1pt,nolistsep] %
  \item \textbf{D14: CelebA.}
  Following the CEM task~\cite{zarlenga2022concept}, the classes of CelebAMask-HQ images~\cite{liu2015deep, lee2020maskgan} are the 96 binary patterns of the eight attributes with prevalence closest to 50\% that have at least 20 training images. 
  The 38 attributes except Attractive and Male, six of them class-defining, serve as concepts, and 35 of them have face-part masks (e.g., skin for Mustache).
  
  \item \textbf{D15: MonuMAI.}
  MonuMAI annotates facades with four architectural styles and 15 elements, each localized by the union of its expert-drawn bounding boxes~\cite{lamas2021monumai}.
  We use a 70/10/20 train/\allowbreak validation/\allowbreak test split of image groups defined by capture time and filename.
  
  \item \textbf{D16: PACO-LVIS.}
  From PACO's annotations of common objects, parts, and attributes~\cite{ramanathan2023paco}, we construct 17,689 object crops (37 classes, 133 official generic-part concepts). 
  We split development crops by source image (12,382 training, 1,769 validation) and hold out the 3,538 official test crops. Concept supervision uses only verified positive and negative federated labels, and part masks support region-level evaluation.

  \item \textbf{D17: Pascal-Part.}
  We use Pascal-Part annotations on PASCAL VOC~\cite{chen2014detect} for 12 object classes, merging left, right, and numbered part variants into 34 generic concepts. %
  We retain square object crops with at least three annotated parts and concepts labeled on at least 20 training objects.

  \item \textbf{D18: North American Birds (NAB).}
  We construct NAB (Figure~\ref{fig:nabirds659_construction}), a large-scale bird dataset for spatial concept evaluation, addressing the lack of pixel-level concept masks in existing bird datasets (e.g., CUB-200~\cite{wah2011caltech}, NABirds~\cite{vanhorn2015building}) and the lack of descriptive visual attributes in generic part-mask datasets (e.g., PACO-LVIS, Pascal-Part).
  It covers 3,580 fine-grained visual concepts, including plumage colors and markings, across 200,039 images of 659 species.
  Its 1,400,771 automatically generated concept masks (Figure~\ref{fig:nab_annotation_examples}) follow the within-species 8:1:1 train/validation/test split (159,889/19,746/20,404 images) and support image-level localization and erasure.
  Species labels support recognition, and field-guide relations define species-level concept targets.
  
  \subparagraph{Concept Acquisition}
  Observable attribute-part phrases from \emph{AMNH Birds of North America}~\cite{dk2020amnhbirds} are linked to region annotations via normalized aliases and to eBird and Macaulay Library images~\cite{sullivan2014ebird} via species records.
  
  \subparagraph{Query Refinement}
  On ten exploration images per species, multimodal language models exclude conflicting concepts, refine queries using SAM~3 masks~\cite{carion2025sam3segmentconcepts}, and store successful queries by species under their original concept labels.
  
  \subparagraph{Candidate Generation and Selection}
  We run each species' queries with SAM~3, keep candidates and \emph{bird} masks with confidence $>0.5$, prune same-query overlaps by descending confidence, and retain candidates with $\geq 90\%$ area inside the \emph{bird}-mask union.
  A multimodal verifier judges sampled high-scoring candidates from the image, mask overlay, and enlarged region, with judgments pooled across species by concept-query pair.
  For each species and concept, we select the query maximizing $a/n$ ($a$ acceptances in $n$ valid judgments).
  Per image, we keep its highest-confidence valid mask if available and $a/n > 0.6$, or else the highest-confidence candidate across queries if \(s_{\mathrm{SAM}}(a+1)/(n+2)\geq 0.5\) using its confidence \(s_{\mathrm{SAM}}\) and that query's counts (see the threshold sensitivity analysis in Section~\ref{sec:expt:robustness}).
\end{itemize}

\subsection{Representative CBM Methods}
\label{sec:cbmbench:methods}

To compare the visual evidence these responses capture, Figure~\ref{fig:cbm_taxonomy} groups CBMs by concept supervision and scoring mechanism, such as image-text matching, attribute prediction, or regional pooling.
All methods use class labels.
\textbf{Annotation-free} CBMs derive concepts from text, pretrained models, or visual data without concept annotations and may train on generated targets.
\textbf{Annotation-based} CBMs use supplied concept labels or labeled examples.
PCBM spans both via its text bank and labeled-example CAV bank~\cite{yuksekgonul2023post}.
Four annotation-free and three annotation-based branches group methods by shared strategy at the leaves of the taxonomy tree.

\definecolor{taxonomyPurple}{HTML}{E8DEF4}
\definecolor{taxonomyBlue}{HTML}{DCEAF7}
\definecolor{taxonomyBlueEdge}{HTML}{668CAD}
\newcommand{\taxonomyDetailFont}{\fontsize{8.5}{10.5}\selectfont}
\tikzstyle{my-box}=[
    rectangle,
    draw=gray!50,
    rounded corners,
    text opacity=1,
    minimum height=2em,
    minimum width=5em,
    inner sep=5pt,
    inner ysep=8pt,
    align=left,
    fill opacity=0.30,
    line width=0.5pt,
]

\tikzstyle{leaf}=[
    my-box,
    minimum height=2em,
    fill=gray!5,
    text=black,
    align=justify,
    font=\taxonomyDetailFont,
    inner xsep=6pt,
    inner ysep=3pt,
    line width=1.0pt,
]

\tikzset{forked edges/.style={edge from parent forked}}

\newsavebox{\taxonomyMeasureBox}
\newsavebox{\taxonomyLayoutBox}
\newlength{\taxonomyLeafWidth}
\newlength{\taxonomyLevelGap}
\newlength{\taxonomyGapExtra}
\newcommand{\taxonomyMeasureLeaf}[1]{%
  \sbox{\taxonomyMeasureBox}{\taxonomyDetailFont
    \begin{tabular}{@{}l@{}}#1\end{tabular}}%
  \ifdim\wd\taxonomyMeasureBox>\taxonomyLeafWidth
    \setlength{\taxonomyLeafWidth}{\wd\taxonomyMeasureBox}%
  \fi
}

\begin{figure*}[!t]
  \centering
  \def\taxonomyLeafTextEncoding{Vocabulary Selection and Gating: \taxpaper{LaBo}{yang2023language}, \taxpaper{V2C-CBM}{he2025v2c}, \taxpaper{CDM}{panousis2023sparse}, \taxpaper{LM4CV}{yan2023learning}.\par
              Text-Reference Matching: \taxpaper{PCBM (text bank)}{yuksekgonul2023post}, \taxpaper{OpenCBM}{tan2024explain}.\par
              Class-Specific Encoding: \taxpaper{CoCoBMs}{jiang2025enhancing}, \taxpaper{ALBM}{zhang2025attribute}.\par
              Reconstructive Encoding: \taxpaper{SpLiCE}{bhalla2024interpreting}, \taxpaper{PCBM-ReD}{gong2026concepts}, \taxpaper{CBM-zero}{wang2025cbmzero}.}
  \def\taxonomyLeafFreeMapping{Similarity Targets: \taxpaper{CBM-Suite}{tapli2026rethinking}, \taxpaper{Sparse-CBM}{semenov2024sparse}, \taxpaper{CLG-CBM}{yu2025language}, \taxpaper{FVLC}{lai2024faithful}, \taxpaper{LF-CBM}{oikarinen2023label}, \taxpaper{HIL-CBM}{xie2026hierarchical}, \taxpaper{FCBM}{du2026flexible}.\par
              Cross-Model Alignment: \taxpaper{Text-to-Concept}{moayeri2023text}, \taxpaper{U-F$^{2}$-CBM}{sammani2026clipfree}.\par
              Generated Concept Labels: \taxpaper{VLG-CBM}{srivastava2024vlg}, \taxpaper{PS-CBM}{zhao2026partially}.}
  \def\taxonomyLeafFreeSpatial{Spatial Concept Aggregation: \taxpaper{CF-CBM}{panousis2024coarse}, \taxpaper{SALF-CBM}{benou2025show}, \taxpaper{OCB}{steinmann2025object}, \taxpaper{CoAt-CBM}{zhong2026concept}.}
  \def\taxonomyLeafDiscovery{Data-Driven Concept Discovery: \taxpaper{UCBM}{schrodi2025selective}, \taxpaper{BotCL}{wang2023bottleneck}, \taxpaper{M-CBM}{desantis2026mechanistic}, \taxpaper{DN-CBM}{rao2024discover}, \taxpaper{DCBM}{prasse2025dcbm}.\par
              Bank Expansion: \taxpaper{Res-CBM}{shang2024incremental}, \taxpaper{HybridCBM}{liu2025hybrid}.}
  \def\taxonomyLeafBasedMapping{Supervision: \taxpaper{Coop-CBM}{sheth2023auxiliary}, \taxpaper{Sequential CBM}{koh2020concept}, \taxpaper{Joint CBM}{koh2020concept}, \taxpaper{Interactive CBM}{chauhan2023interactive}.\par
              Example Alignment: \taxpaper{PCBM (CAV bank)}{yuksekgonul2023post}, \taxpaper{CSS}{selvaraj2024alignment}.\par
              Information Control: \taxpaper{Minimal-CBM}{almudevar2026never}, \taxpaper{CIBM}{galliamov2026cibm}.\par
              Hybrid: \taxpaper{CBM-AUC}{sawada2022concept}, \taxpaper{Decoupling-CBM}{zhang2025decoupling}.}
  \def\taxonomyLeafBasedSpatial{Patch Pooling and Prototypes: \taxpaper{DOT-CBM}{xie2025discovering}, \taxpaper{ProtoCBM}{huang2024concept}, \taxpaper{SL-CBM}{zhang2026slcbm}.\par
              Region Supervision: \taxpaper{PGCM}{colamonaco2026prototype}, \taxpaper{EA-CBM}{yan2026eacbm}.}
  \def\taxonomyLeafStructured{Concept Embedding Representations: \taxpaper{MixCEM}{zarlenga2025avoiding}, \taxpaper{SSCBM}{hu2025semi}, \taxpaper{CEM}{zarlenga2022concept}, \taxpaper{IntCEM}{zarlenga2023learning}.\par
              Stochastic Dependencies: \taxpaper{SCBM}{vandenhirtz2024stochastic}, \taxpaper{Post-hoc SCBM}{hoffmann2025posthoc}.\par
              Probabilistic Inference: \taxpaper{Energy-CBM}{xu2024energy}, \taxpaper{Counterfactual CBM}{dominici2025counterfactual}, \taxpaper{ProbCBM}{kim2023probabilistic}.}
  \setlength{\taxonomyLeafWidth}{0.37\textwidth}
  \setlength{\taxonomyLevelGap}{12pt}
  \newcommand{\taxonomyDrawTree}{%
    \begin{forest}
      forked edges,
      for tree={
        grow=east,
        reversed=true,
        anchor=west,
        parent anchor=east,
        child anchor=west,
        base=center,
        font=\normalsize,
        rectangle,
        draw=gray,
        rounded corners,
        text centered,
        minimum width=8em,
        edge+={darkgray, line width=0.5mm},
        s sep=3.5pt,
        l sep=\taxonomyLevelGap,
        fork sep=6pt,
        inner xsep=5pt,
        inner ysep=6pt,
        line width=1.0pt,
        text width=35em,
        ver/.style={rotate=90, child anchor=north, parent anchor=south, anchor=center},
      },
      where level=1{font=\normalsize,text width=7.4em}{},
      where level=2{font=\taxonomyDetailFont,text width=9.0em}{},
      where level=3{font=\taxonomyDetailFont,text width=\taxonomyLeafWidth}{},
      [
        {\fontsize{10}{12}\selectfont\textbf{Concept Bottleneck Models}},
        ver,
        text width=22em,
        fill=taxonomyPurple,
        draw=gray!80!black,
        line width=0.64pt
        [
          {\fontsize{9}{11}\selectfont\textbf{Annotation-Free}},
          fill=c1,
          draw=c4!55,
          line width=0.64pt,
          [
            {\taxonomyDetailFont\textbf{Text Encoding}},
            fill=c1!80,
            draw=c4!55,
            line width=0.64pt,
            [
              {\taxonomyLeafTextEncoding},
              leaf,
              fill=c1,
              draw=c4!35
            ]
          ]
          [
            {\taxonomyDetailFont\textbf{Learned Mapping}},
            fill=c1!80,
            draw=c4!55,
            line width=0.64pt,
            [
              {\taxonomyLeafFreeMapping},
              leaf,
              fill=c1,
              draw=c4!35
            ]
          ]
          [
            {\taxonomyDetailFont\textbf{Spatial Aggregation}},
            fill=c1!80,
            draw=c4!55,
            line width=0.64pt,
            [
              {\taxonomyLeafFreeSpatial},
              leaf,
              fill=c1,
              draw=c4!35
            ]
          ]
          [
            {\taxonomyDetailFont\textbf{Concept Discovery}},
            fill=c1!80,
            draw=c4!55,
            line width=0.64pt,
            [
              {\taxonomyLeafDiscovery},
              leaf,
              fill=c1,
              draw=c4!35
            ]
          ]
        ]
        [
          {\fontsize{9}{11}\selectfont\textbf{Annotation-Based}},
          fill=taxonomyBlue!90,
          draw=taxonomyBlueEdge!60,
          line width=0.64pt,
          [
            {\taxonomyDetailFont\textbf{Learned Mapping}},
            fill=taxonomyBlue!80,
            draw=taxonomyBlueEdge!60,
            line width=0.64pt,
            [
              {\taxonomyLeafBasedMapping},
              leaf,
              fill=taxonomyBlue,
              draw=taxonomyBlueEdge!45
            ]
          ]
          [
            {\taxonomyDetailFont\textbf{Spatial Aggregation}},
            fill=taxonomyBlue!80,
            draw=taxonomyBlueEdge!60,
            line width=0.64pt,
            [
              {\taxonomyLeafBasedSpatial},
              leaf,
              fill=taxonomyBlue,
              draw=taxonomyBlueEdge!45
            ]
          ]
          [
            {\taxonomyDetailFont\textbf{Structured States}},
            fill=taxonomyBlue!80,
            draw=taxonomyBlueEdge!60,
            line width=0.64pt,
            [
              {\taxonomyLeafStructured},
              leaf,
              fill=taxonomyBlue,
              draw=taxonomyBlueEdge!45
            ]
          ]
        ]
      ]
    \end{forest}%
  }
  \sbox{\taxonomyLayoutBox}{\taxonomyDrawTree}
  \setlength{\taxonomyGapExtra}{\dimexpr\textwidth-\wd\taxonomyLayoutBox-1pt\relax}
  \addtolength{\taxonomyLeafWidth}{\taxonomyGapExtra}
  {\emergencystretch=1.5em\taxonomyDrawTree}
  \vspace{-1.0em}
  \caption{\textbf{Taxonomy of CBMs.} 
  We group methods first by whether concept-layer construction requires external concept annotations, then by the primary bottleneck mechanism. 
  PCBM appears under its text-bank and CAV-bank configurations; CIBM denotes its supervised CBM configuration. Each leaf lists representative methods.}
  \label{fig:cbm_taxonomy}
  \vspace{-0.25em}
\end{figure*}
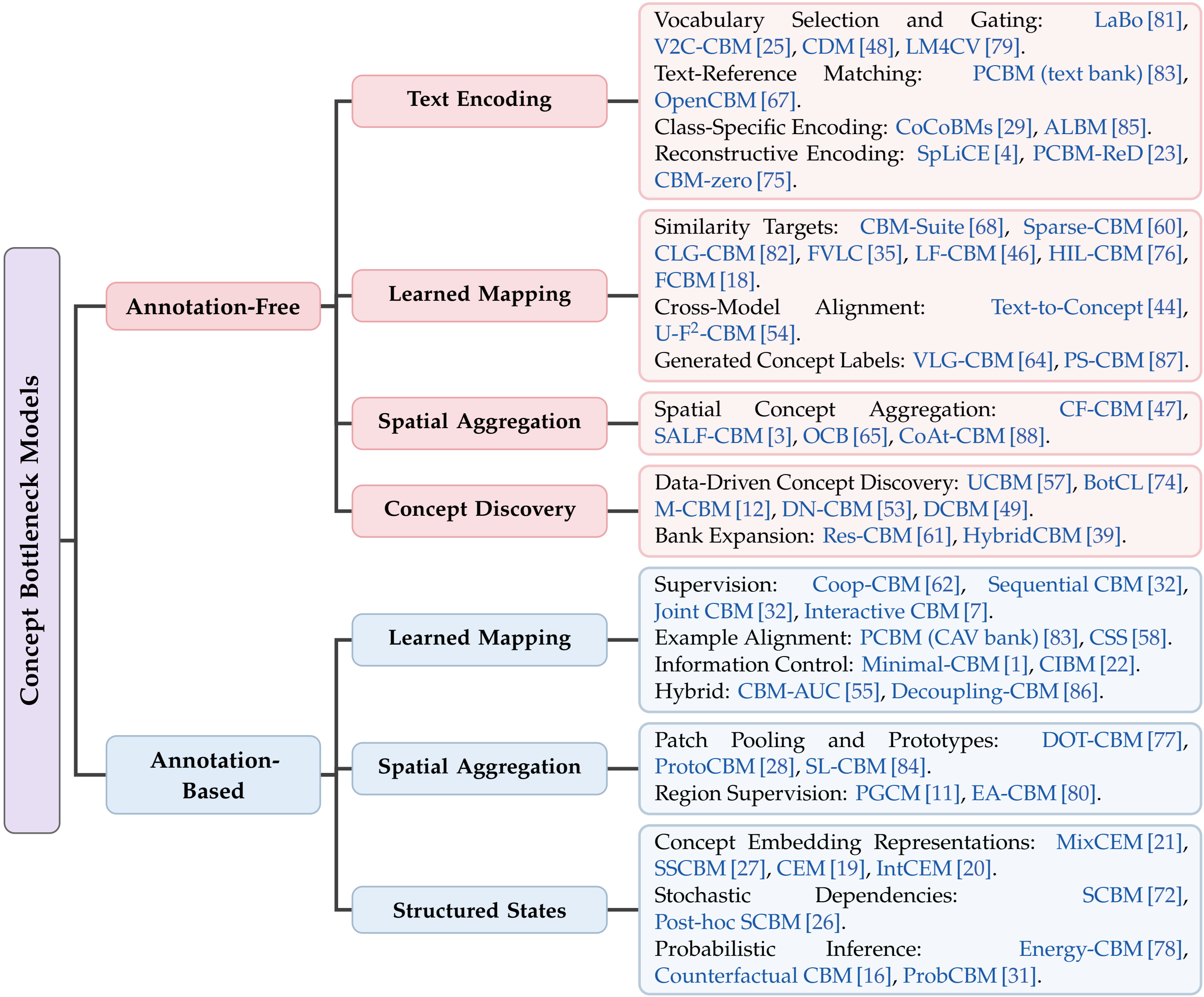

Among annotation-free methods, \textbf{Text Encoding} scores concepts by image-text alignment. 
LaBo and LM4CV select compact, discriminative vocabularies~\cite{yang2023language,yan2023learning}, while V2C-CBM filters terms using visual evidence~\cite{he2025v2c}. 
Other methods sparsely gate concepts~\cite{panousis2023sparse}, use class-specific concept encodings~\cite{jiang2025enhancing, zhang2025attribute}, match visual features to text references~\cite{yuksekgonul2023post, tan2024explain}, or decompose those features into textual concepts~\cite{bhalla2024interpreting, gong2026concepts, wang2025cbmzero}.
\textbf{Learned Mapping} fits image-to-concept predictors to generated targets. 
LF-CBM projects features to match CLIP concept scores~\cite{oikarinen2023label}, FCBM supports flexible concept spaces~\cite{du2026flexible}, and CBM-Suite learns nonlinear projections~\cite{tapli2026rethinking}.
Extensions explore faithful, hierarchical, sparse, or continual projections~\cite{lai2024faithful,xie2026hierarchical,semenov2024sparse,yu2025language} and cross-model alignment in concept space~\cite{moayeri2023text, sammani2026clipfree}.
VLG-CBM derives binary targets from an open-vocabulary detector~\cite{srivastava2024vlg}, and PS-CBM from an MLLM's concept-class assignments~\cite{zhao2026partially}.
\textbf{Spatial Aggregation} pools local features, patches, or object representations~\cite{panousis2024coarse, benou2025show, steinmann2025object, zhong2026concept}.
\textbf{Concept Discovery} extracts~\cite{schrodi2025selective, rao2024discover, prasse2025dcbm, wang2023bottleneck, desantis2026mechanistic} or expands~\cite{shang2024incremental, liu2025hybrid} a concept basis from visual representations. 
Some annotation-free CBMs approach linear-probe accuracy despite concept scores reflecting class-correlated cues outside named regions.

Supplied labels give annotation-based CBMs explicit concept targets and support test-time correction.
\textbf{Learned Mapping} includes sequential or joint training of concept and class predictors~\cite{koh2020concept}, PCBM's CAVs learned from labeled examples~\cite{yuksekgonul2023post}, and Minimal-CBM's per-channel information constraints~\cite{almudevar2026never}. 
Variants add auxiliary concepts or channels~\cite{sheth2023auxiliary,sawada2022concept,zhang2025decoupling}, align features with labeled examples~\cite{selvaraj2024alignment}, constrain information flow~\cite{galliamov2026cibm}, or select test-time concept queries~\cite{chauhan2023interactive}.
\textbf{Spatial Aggregation} pools concept maps~\cite{zhang2026slcbm}, matches patches to prototypes~\cite{huang2024concept}, and aligns patches with concepts by optimal transport~\cite{xie2025discovering}. 
PGCM and EA-CBM also train with concept-region masks~\cite{colamonaco2026prototype, yan2026eacbm}.
\textbf{Structured States} model concepts through embeddings~\cite{zarlenga2022concept, zarlenga2023learning, zarlenga2025avoiding, hu2025semi}, stochastic dependencies~\cite{vandenhirtz2024stochastic, hoffmann2025posthoc}, or probabilistic inference~\cite{kim2023probabilistic, xu2024energy, dominici2025counterfactual}.

We select sixteen CBMs (eight per family) spanning direct text scoring, mappings trained on generated or supplied targets, and spatial aggregation with and without region supervision.
Their released implementations classify solely from named scalar concept responses and can recompute them after image erasure, letting us compare predictive utility and the visual evidence supporting each response.

\paragraph{Predictive References}
Two references assess classification from frozen visual features and from frozen image-text concept scores.
\begin{itemize}[left=1pt,nolistsep] %
  \item \textbf{M1: Linear Probe (LP).}
  A linear classifier fitted to frozen visual features provides the classification-only reference, without concepts.

  \item \textbf{M2: CLIP-score (CLIP-S).}
  The common dense head classifies from frozen image-text similarities, which also serve as concept responses for evidence evaluation in Tasks~2 and~3~\cite{radford2021learning}.
\end{itemize}

\paragraph{Annotation-Free CBMs}
The eight selected methods use text-derived scores or automatically generated concept targets in place of annotations.
\begin{itemize}[left=1pt,nolistsep] %
  \item \textbf{M3: LaBo.}
  Submodular optimization selects diverse, discriminative textual concepts whose CLIP similarities feed the classifier~\cite{yang2023language}.

  \item \textbf{M4: LF-CBM.}
  LF-CBM filters textual concepts, projects visual features to match their CLIP scores, and fits a sparse classifier on the resulting projected concept responses~\cite{oikarinen2023label}.

  \item \textbf{M5: LM4CV.}
  A learning-to-search procedure selects a compact set of descriptive attributes for recognition via CLIP similarity~\cite{yan2023learning}.

  \item \textbf{M6: V2C-CBM.}
  Visual evidence filters the text vocabulary, and a vision-to-concept tokenizer maps images to tokens for the retained concepts~\cite{he2025v2c}.

  \item \textbf{M7: VLG-CBM.}
  An open-vocabulary detector supplies grounded binary pseudo-labels for training an explicit concept predictor~\cite{srivastava2024vlg}.

  \item \textbf{M8: PS-CBM.}
  PS-CBM filters MLLM-proposed concepts by CLIP alignment, merges those shared across classes, and trains its concept layer on the resulting binary labels~\cite{zhao2026partially}.

  \item \textbf{M9: FCBM.}
  FCBM maps visual features into a flexible, supplied concept space and classifies from its concept coordinates~\cite{du2026flexible}.

  \item \textbf{M10: CBM-Suite.}
  A nonlinear projection maps frozen visual features to vision-language concept targets, and the classifier learns from the resulting concept coordinates~\cite{tapli2026rethinking}.
\end{itemize}

\begin{figure*}[!t]
\centering
\includegraphics[width=0.99\textwidth]{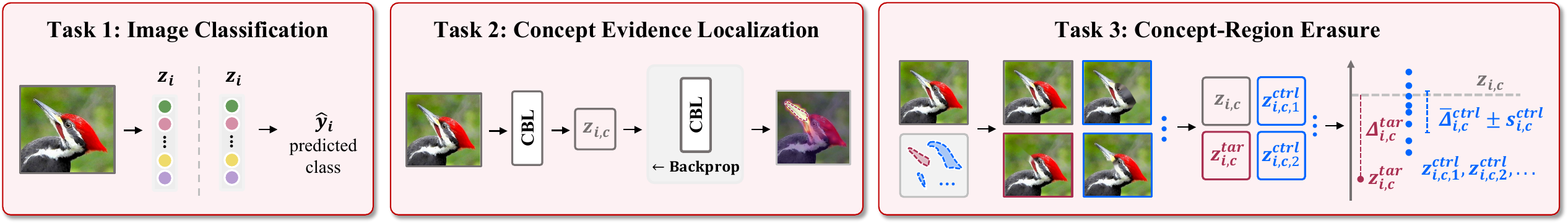}
\vspace{-0.75em}
\caption{\textbf{Three diagnostic tasks for prediction and concept grounding.} 
Task 1 shows classification from the concept vector \(\bm{z}_i\).
Task 2 backpropagates one response \(z_{i,c}\) through the concept bottleneck layer (CBL) to obtain its attribution map.
In Task 3, the vertical position gives the response before erasure (gray line) and after independent target (magenta) and control (blue) erasures. The blue interval summarizes control changes from the original response (mean \(\pm\) SD).}
\label{fig:t2_t3_overview}
\end{figure*}

\paragraph{Annotation-Based CBMs}
These eight methods use supplied concept labels or labeled examples. PGCM and EA-CBM also train with region masks. 
We evaluate EA-CBM and PGCM on all five region datasets.
\begin{itemize}[left=1pt,nolistsep] %
  \item \textbf{M11: Sequential CBM (Seq-CBM).}
  It trains and freezes the concept predictor, then fits a classifier on its concept logits~\cite{koh2020concept}.

  \item \textbf{M12: Joint CBM.}
  It jointly trains the concept predictor and classifier with a weighted sum of concept and class losses~\cite{koh2020concept}.

  \item \textbf{M13: PCBM-CAV (PCBM).}
  Non-residual PCBM classifies frozen visual features solely by their geometric margins along CAVs learned from positive and negative concept examples~\cite{yuksekgonul2023post}.

  \item \textbf{M14: Minimal-CBM (Min-CBM).}
  An information bottleneck limits concept-irrelevant information in each concept channel~\cite{almudevar2026never}.

  \item \textbf{M15: SL-CBM.}
  Semantic pooling converts spatial concept maps into classification logits~\cite {zhang2026slcbm}.

  \item \textbf{M16: ProtoCBM.}
  ProtoCBM matches image patches to class-specific prototypes and maps their activations to concept logits for classification~\cite{huang2024concept}.

  \item \textbf{M17: PGCM.}
  PGCM segments one part region per concept slot, assigns each slot to learned prototypes, and classifies the thresholded slot concepts with an MLP classification head~\cite{colamonaco2026prototype}.

  \item \textbf{M18: EA-CBM.}
  EA-CBM aligns each concept's spatial evidence map with its annotated regions during training and averages the map to obtain the bottleneck response~\cite{yan2026eacbm}.
\end{itemize}

\subsection{Diagnostic Tasks for Prediction and Concept Grounding}
\label{sec:cbmbench:tasks}

A model can predict both a class and a concept label correctly from a cue outside the concept's annotated region.
Alongside classification, we therefore test the two failures in Figure~\ref{fig:teaser}: where the model assigns relevance for a given concept response, and whether erasing the named region suppresses that response more than erasing matched controls (Figure~\ref{fig:t2_t3_overview}).

\paragraph{Task 1: Image Classification}
Each CBM computes \(\bm{z}=\bm{g}(\bm{\phi}(\bm{x}))\) and predicts \(\hat{y}=\bm{f}(\bm{z})\), retaining its own optimization procedure for both mappings.
We evaluate accuracy and macro-F1 alongside bottleneck efficiency, concept usage, vocabulary selectivity, and agreement with available concept labels.
Concept supervision and label-based evaluation use the dataset targets in Section~\ref{sec:cbmbench:datasets}. 
On NAB, image \(i\) inherits its species row \(\bm{A}_{y_i,:}\) from \(\bm{A}\in\{0,1\}^{|\mathcal{Y}|\times|\mathcal{C}|}\), with 1's for field-guide species-concept relations and 0's elsewhere. 
Concept mAP (C-mAP) and Concept AUROC (C-AUROC) on NAB thus measure agreement with species-level targets (Section~\ref{sec:cbmbench:metrics}).

\paragraph{Task 2: Concept Evidence Localization}
On the five datasets with region annotations, we evaluate positive test pairs \((\bm{x}_i,c)\) whose target mask \(\mathcal{R}_{i,c}\) remains nonempty after preprocessing.
We backpropagate the scalar response \(z_{i,c}=z_c(\bm{x}_i)\) used by the classifier to the designated spatial feature layer, obtaining a nonnegative Grad-CAM map \(G_{i,c}\) over the model-input domain \(\Omega\)~\cite{selvaraju2017grad}.
Concept Trustworthiness Score (CTS) tests whether a fixed box around the attribution peak overlaps the target (Section~\ref{sec:cbmbench:metrics}). 
Area-Calibrated Relevance Concentration (ACRC) compares the target's share of relevance with its share of image area, accounting for the greater relevance that even a uniform map assigns to larger regions than to smaller ones.

\paragraph{Task 3: Concept-Region Erasure}
To control for changes caused by erasure itself, we erase the target and each control independently from the original image using identical mask dilation, Telea inpainting, and boundary feathering.
\emph{Within-object controls} are approximately area-matched non-target regions inside the annotated object; \emph{Other-concept controls} are regions of other annotated concepts disjoint from the target, prioritized by similarity to its area; and \emph{Pooled controls} combine both sets. 
We recompute the target and control responses \(z^{\mathrm{tar}}_{i,c}\) and \(z^{\mathrm{ctrl},j}_{i,c}\) through the full image-to-concept mapping. 
For pairs with at least three controls of the evaluated type, Concept Erasure Specificity (CES) compares their changes from \(z_{i,c}\) (Section~\ref{sec:cbmbench:metrics}).
Each spatial metric uses the same eligible pairs across methods. Pairs for concepts a method omits during selection retain a score of 0 in its ACRC and CES averages.

\subsection{Metrics for Predictive Utility and Concept Evidence}
\label{sec:cbmbench:metrics}

CBMs with similar accuracy can differ in how many concepts they retain, how many contribute to each prediction, and which visual cues those concepts track. We therefore measure predictive performance and bottleneck use (E1--E4), concept-label agreement and vocabulary selectivity (E5--E7), evidence localization (E8--E9), and erasure specificity (E10).

\paragraph{Predictive-Utility Metrics}
These metrics measure classification performance and bottleneck efficiency.
\begin{itemize}[left=1pt,nolistsep] %
  \item \textbf{E1: Classification Accuracy (ACC).}
  ACC is the fraction of test images assigned the correct class.

  \item \textbf{E2: Macro-F1 (F1).}
  Macro-F1 averages class-wise F1 scores with equal weight regardless of class frequency. A class receives zero F1 when both its precision and recall are zero.

  \item \textbf{E3: Concept-Efficient Accuracy (CEA).}
  CEA discounts accuracy for bottleneck size~\cite{zhao2026partially}. 
  Let \(m\) count the concept coordinates retained for prediction and \(b=\lceil\log_2|\mathcal{Y}|\rceil\) be the minimum number of binary coordinates needed to distinguish the classes. Let \(\beta>0\) control the size penalty. Then,
  \begin{equation}\label{eq:cea}
    \mathrm{CEA} = \mathrm{ACC} / (\log_b m)^{\beta}.
  \end{equation}
  Higher CEA rewards accurate prediction with fewer concepts. The metric applies only to models with an explicit bottleneck.

  \item \textbf{E4: Number of Contributing Concepts (NCC).}
  NCC counts the fewest concepts that account for a fraction \(\eta\in(0,1]\) of the total absolute contribution to a prediction~\cite{desantis2026mechanistic}. 
  For a linear head with weights \(W_{y,c}\), concept \(c\)'s absolute contribution to the predicted class \(\hat{y}_i\) is \(u_{i,c} = |z_{i,c}W_{\hat{y}_i,c}|\).
  Sorting contributions as \((u_{i,(1)} \geq \cdots \geq u_{i,(m)})\) gives the per-image count and its test-set mean,
  \begin{equation}\label{eq:ncc_count} %
    \kappa_i
    =
    \min\{\ell: \sum_{j=1}^{\ell}u_{i,(j)} \geq \eta\sum_{c=1}^{m}u_{i,c}\},
  \end{equation}
  \begin{equation}\label{eq:ncc}
    \mathrm{NCC}_{\mathrm{pred}}(\eta)
    =
    \frac{1}{|\mathcal{D}_{\mathrm{test}}|}\sum_i\kappa_i.
  \end{equation}
  We set \(\kappa_i=0\) if all contributions vanish. Lower NCC means fewer concepts cover the \(\eta\) on average. 
  Comparisons depend on the dataset and \(m\). 
  For nonlinear heads, we explicitly label the local-Jacobian variant \(u_{i,c}=|z_{i,c}\,\partial f_{\hat{y}_i}(\bm{z}_i)/\partial z_{i,c}|\), which reduces to \(|z_{i,c}W_{\hat{y}_i,c}|\) for linear heads.
\end{itemize}

\paragraph{Concept-Evaluation Metrics}
We assess concept prediction, vocabulary selectivity, localization, and erasure specificity.
\begin{itemize}[left=1pt,nolistsep] %
  \item \textbf{E5: Concept AUROC (C-AUROC).}
  Per-concept AUROC measures how often a positive example outscores a negative one, with half credit for ties~\cite{desantis2026mechanistic}. 
  We macro-average over \(\mathcal{C}_{\pm}\), the concepts with both positive and negative test targets (Section~\ref{sec:cbmbench:tasks}). 
  Higher values mean better discrimination between positives and negatives.

  \item \textbf{E6: Concept Mean Average Precision (C-mAP).}
  For each \(c\in\mathcal{C}_{\pm}\), we rank test examples with valid targets by decreasing \(z_{i,c}\) and sum precision weighted by recall increments. 
  C-mAP averages these per-concept scores equally. 
  Higher values indicate better retrieval of positives.

  \item \textbf{E7: Goodness of Concepts (GoC).}
  GoC evaluates the selectivity of a method's final native concept bank \(\mathcal{C}_{\mathrm{native}}\) in the visual domain, independently of its learned responses \(z_{i,c}\)~\cite{tapli2026rethinking}. 
  Using the corresponding vision-language backbone, we standardize each image-text similarity as:
  \begin{equation}\label{eq:goc_activation}
    s_{i,c}
    =
    \frac{\cos(E_{\mathrm{img}}(\bm{x}_i),E_{\mathrm{text}}(c)) - \mu_c}{\max(\sigma_c,\varepsilon)},
  \end{equation}
  where \(\mu_c\) and \(\sigma_c\) are the training-split mean and standard deviation for concept \(c\), and \(\varepsilon>0\) stabilizes the denominator. 
  Let \(\operatorname{Top}_L\) retain the \(L=\min(100,|\mathcal{C}_{\mathrm{native}}|)\) largest responses. With \(\operatorname{Ent}(\bm{p})=-\sum_j p_j\log p_j\), define \(\operatorname{Ent}_L(\bm{v})=\operatorname{Ent}(\operatorname{softmax}(\operatorname{Top}_L(\bm{v})))\). 
  The task-agnostic (TA) and task-specific (TS) scores are:
  \begin{equation}\label{eq:goc_task_agnostic}
    \mathrm{GoC}_{\mathrm{TA}}
    =
    \frac{1}{|\mathcal{D}_{\mathrm{test}}|}
    \sum_i \operatorname{Ent}_L(\bm{s}_i),
  \end{equation}
  \begin{equation}\label{eq:goc_task_specific}
    \mathrm{GoC}_{\mathrm{TS}} 
    = 
    \frac{1}{|\mathcal{Y}|} \sum_{y\in\mathcal{Y}}\operatorname{Ent}_L(\bar{\bm{s}}_y),
  \end{equation}
  where \(\bar{\bm{s}}_y=|\mathcal{D}_y|^{-1}\sum_{i\in\mathcal{D}_y}\bm{s}_i\) averages over test images of class \(y\). Lower entropy indicates more selective responses for individual images (TA) or class-average profiles (TS).

  \item \textbf{E8: Concept Trustworthiness Score (CTS).} 
  In the \(224\!\times\!224\) input, we center a \(91\!\times\!91\) box \(B_{91}\) at the attribution peak \(p^\star_{i,c}=\argmax_{p\in\Omega}G_{i,c}(p)\).
  We adapt the point-based criterion~\cite{huang2024concept} to masks by counting target overlap as a hit, \(\xi_{i,c}\!=\!\bm{1}[B_{91}(p^\star_{i,c}) \cap \mathcal{R}_{i,c}\!\neq\!\varnothing]\). 
  Let \(\mathcal{I}_c\) contain the eligible positive test indices for \(c\), and \(\mathcal{C}_+=\{c:\mathcal{I}_c\neq\varnothing\}\).
  CTS is the hit rate macro-averaged over concepts:
  \begin{equation}\label{eq:cts}
    \mathrm{CTS}
    =
    \frac{1}{|\mathcal{C}_{+}|}\sum_{c\in\mathcal{C}_{+}}
    \frac{1}{|\mathcal{I}_c|}\sum_{i\in\mathcal{I}_c}\xi_{i,c}.
  \end{equation}
  Higher CTS indicates more frequent target hits.

  \item \textbf{E9: Area-Calibrated Relevance Concentration (ACRC).}
  ACRC measures how much attribution falls inside the target relative to its area. We min--max scale each nonzero map \(G_{i,c}\), as in Grad-CAM, and normalize it to unit mass over \(\Omega\). 
  A zero map assigns zero relevance everywhere. The target's relevance and area fractions are \(S^{R}_{i,c} = \sum_{p\in\mathcal{R}_{i,c}}G_{i,c}(p)\) and \(\pi^{R}_{i,c} = |\mathcal{R}_{i,c}|/|\Omega|\), respectively.
  Subtracting the uniform reference and scaling by the maximum possible excess gives:
  \begin{equation}
    \mathrm{ACRC}_{i,c}
    =
    \frac{S^{R}_{i,c}-\pi^{R}_{i,c}}
    {\max(1-\pi^{R}_{i,c},\varepsilon_R)},
    \label{eq:acrc}
  \end{equation}
  with stabilizer \(\varepsilon_R>0\). 
  Target relevance above, at, or below the uniform baseline yields positive, zero, or negative ACRC, respectively.
  Full target concentration scores one if \(1-\pi^R_{i,c}\geq\varepsilon_R\). 
  We report the mean over \(\mathcal{I}_{\mathrm{mask}}\), the fixed set of test pairs with nonempty annotated masks.

  \item \textbf{E10: Concept Erasure Specificity (CES).}
  CES measures how far the target-erased response falls below the mean control-erased response relative to control variability. 
  For control protocol \(q\in\mathcal{Q}\), let \(\mathcal{M}_{i,c}^{(q)}=\{\mathcal{M}_{i,c}^{(q,j)}\}_{j=1}^{N_{i,c}^{(q)}}\) be the selected non-target regions. 
  The fixed evaluation set \(\mathcal{I}_q\) contains pairs with a nonempty target and \(N_{i,c}^{(q)}\geq N_{\min}\) controls, where \(N_{\min}\geq2\). 
  Applying the same operator \(\operatorname{Erase}(\bm{x},\mathcal{S})\) to each region gives the signed changes in the concept response:
  \vspace{-0.5em}
  \begin{equation}
    \Delta^{\mathrm{tar}}_{i,c}
    =
    z_c(\operatorname{Erase}(\bm{x}_i,\mathcal{R}_{i,c}))-z_{i,c},
    \label{eq:ces_target_delta}
  \end{equation}
  \vspace{-0.5em}
  \begin{equation}
    \Delta^{\mathrm{ctrl},q,j}_{i,c}
    =
    z_c(\operatorname{Erase}(\bm{x}_i,\mathcal{M}_{i,c}^{(q,j)}))-z_{i,c}.
    \label{eq:ces_control_delta}
  \end{equation}
  Let \(\overline{\Delta}^{\mathrm{ctrl},q}_{i,c}\) and \(s^{\mathrm{ctrl},q}_{i,c}\) be the mean and population standard deviation of the control changes. 
  The zero-centered score of each pair is:
  \vspace{-0.5em}
  \begin{equation}
    \textstyle \mathrm{CES}_{q}(i,c)
    = 
    2\operatorname{sigmoid}\bigg(
      \frac{\overline{\Delta}^{\mathrm{ctrl},q}_{i,c}-\Delta^{\mathrm{tar}}_{i,c}}{\tau(s^{\mathrm{ctrl},q}_{i,c}+\varepsilon_C)}
    \bigg)-1,
    \label{eq:ces}
  \end{equation}
  where \(\operatorname{sigmoid}(t)=(1+e^{-t})^{-1}\), \(\varepsilon_C>0\) stabilizes the denominator, and \(\tau>0\) controls sensitivity to the standardized margin. 
  CES is positive when the target-erased response is lower than the mean control-erased response, zero at equality, and larger for greater standardized separation in that direction. We report the arithmetic mean over \(\mathcal{I}_q\) and write CES-W, CES-O, and CES-P for within-object, other-concept, and pooled controls.
\end{itemize}

\section{Experiments}
\label{sec:expt}

\begin{figure*}[!t]
\centering
\includegraphics[width=0.98\textwidth]{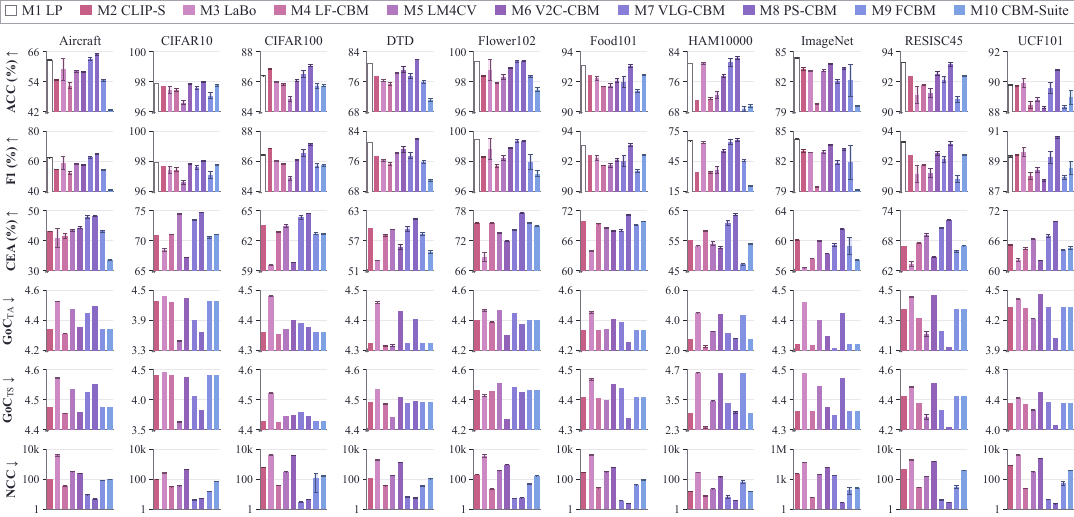}
\vspace{-0.5em}
\caption{\textbf{Classification and concept use on the ten datasets without concept annotations (D1--D10).} Each column compares the two predictive references (M1--M2) and eight annotation-free CBMs (M3--M10) on one dataset. Rows show ACC, F1, and CEA (higher is better), followed by \(\mathrm{GoC}_{\mathrm{TA}}\), \(\mathrm{GoC}_{\mathrm{TS}}\), and NCC (lower is better). The outlined Linear Probe appears only in the classification rows. Bars and whiskers show three-run means and \(\pm1\) sample standard deviation. Axis limits vary by panel, breaks mark truncated axes, and NCC uses a log scale.}
\label{fig:public_all}
\vspace{-0.5em}
\end{figure*}

We examine whether the most accurate CBMs ground their concept responses in the named visual evidence and whether those responses help users inspect or correct predictions. 
Six research questions (RQs) guide the evaluation.
\begin{itemize}[left=1pt,nolistsep] %
  \item \textbf{RQ1: Classification.} How accurately do CBMs classify images across annotation regimes? How closely do concept responses match available labels, and how does accuracy-based model selection affect this agreement? (Section~\ref{sec:expt:classification})

  \item \textbf{RQ2: Localization.} Does attribution concentrate on the named region, and does it move to a different region when the queried concept changes within an image? (Sections~\ref{sec:expt:localization}--\ref{sec:expt:bodyparts})

  \item \textbf{RQ3: Erasure.} Does erasing the named region suppress its concept response more, and more often, than erasing matched controls in the same image? (Sections~\ref{sec:expt:erasure} and~\ref{sec:expt:erasure_responses})

  \item \textbf{RQ4: Use.} Does the concept layer help users correct predictions, identify contributing concepts, detect errors, and inspect explanations for individual images? (Sections~\ref{sec:expt:correction}--\ref{sec:expt:case})

  \item \textbf{RQ5: Ranking.} Which methods lead on each dimension? Do rankings agree across dimensions and backbones? (Section~\ref{sec:expt:ranking})

  \item \textbf{RQ6: Robustness.} How sensitive are evidence-based method rankings to attribution methods, erasure operators, control regions, and NAB annotation selection? (Section~\ref{sec:expt:robustness})
\end{itemize}

\subsection{Experimental Setup}
\label{sec:expt:setup}

We adapt each released code to CLIP ViT-L/14~\cite{radford2021learning} and the shared data splits, preserving its concept construction, training objectives, and classifier (Sections~\ref{sec:cbmbench:datasets} and \ref{sec:cbmbench:methods}). 
Joint CBM fits a linear concept extractor on frozen image features.
PGCM uses frozen patch tokens from the final transformer block to segment one slot per region concept, while ProtoCBM and EA-CBM fine-tune that block. On NAB, PGCM's 400-epoch second stage diverged after prototype replacement in all three runs. Shortening this stage to 30 epochs, with prototype replacement at epoch~15, lowered validation loss in every run.

We start from each method's released hyperparameters, set missing values, and assess changes on validation data (Appendix~\ref{sec:appendix:implementation}).
For each method-backbone-dataset combination, we train the selected configuration with three random seeds and evaluate each run once on the test split. 
For each method-dataset pair, we use one trained model for per-image analyses and repeat Tasks~1--3 with CLIP RN50 (Appendix~\ref{sec:appendix:rn50}).

For the evidence tests (Sections~\ref{sec:cbmbench:tasks} and~\ref{sec:cbmbench:metrics}), we hold model parameters fixed and apply identical resizing and cropping to each image and its masks. 
We localize each scalar concept response \(z_c(\bm{x})\) used for classification with Grad-CAM~\cite{selvaraju2017grad} at the last spatial layer before pooling. 
For ViT-L/14 global-feature heads, this is the final block input. 
For spatial heads, we use SL-CBM's token-level concept map, ProtoCBM's prototype activation maps, PGCM's slot regions, or EA-CBM's concept map, where Grad-CAM recovers the evidence map.

For erasure, all methods use the same deterministic interventions on targets and controls at \(224\times224\) input resolution. 
We dilate each mask by 3 pixels, apply Telea inpainting with a 3-pixel radius, and feather the boundary with a 5-pixel Gaussian. 
Primary CES pools within-object and other-concept controls (\(N_{\min}=3\), \(\tau=1\), \(\varepsilon_C=10^{-6}\)). We set \(\varepsilon_R=10^{-2}\) for ACRC, exponent \(\beta=0.25\) for CEA~\cite{zhao2026partially}, and coverage \(\eta=0.95\) for NCC. Spatial robustness tests cover all 17 concept-producing methods on both PACO-LVIS and NAB, as reported in Section~\ref{sec:expt:robustness}.

To interpret localization and erasure results across the region-annotated datasets, we group methods by how they form and supervise their concept responses into the following four groups.
\begin{itemize}[left=1pt,nolistsep] %
  \item \textbf{Text Similarity}: CLIP-S, LaBo, LF-CBM, LM4CV, V2C-CBM, FCBM, and CBM-Suite derive concept scores from image-text similarity, directly or through a learned mapping.
  
  \item \textbf{Per-Image Concept Targets}: VLG-CBM, PS-CBM, Seq-CBM, Joint CBM, PCBM, and Min-CBM learn from generated or annotated image-level concept targets rather than region masks.
  
  \item \textbf{Patch Pooling and Prototypes}: SL-CBM and ProtoCBM pool concept maps and prototype activations across image patches.
  
  \item \textbf{Region Supervision}: PGCM and EA-CBM train their concept maps with annotated concept-region masks as spatial targets.
\end{itemize}
Figures follow the method order in Section~\ref{sec:cbmbench:methods}.

\subsection{Task 1: Image Classification}
\label{sec:expt:classification}

We first assess classification on ten datasets without concept annotations (D1--D10), where each method builds its own concept bank. 
On the eight with concept labels (D11--D18), we also ask whether the individual responses used for classification agree with their named properties.

\paragraph{Without Concept Annotations}
Figure~\ref{fig:public_all} shows that with method-specific vocabularies, the strongest annotation-free CBMs match or exceed Linear Probe on most datasets. 
PS-CBM ranks first or ties for first on seven of ten.
Similar accuracy can conceal substantial differences in concept use.
Depending on the method, a handful to tens of thousands of concepts account for 95\% of the absolute contribution to a prediction (NCC). 
CEA changes the accuracy ranking by penalizing the total number of retained concepts.
GoC measures a different property, vocabulary selectivity, and its leader varies by dataset.
On HAM10000, several methods have much lower macro-F1 than ACC, revealing uneven performance across its seven diagnostic classes.

\begin{figure*}[!t]
\centering
\includegraphics[width=0.99\textwidth]{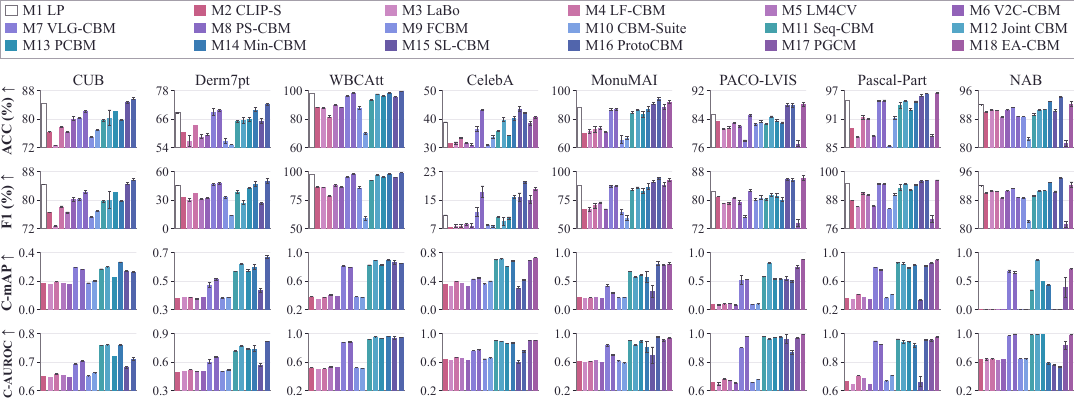}
\caption{\textbf{Classification and concept prediction on the eight datasets with concept labels (D11--D18).} Rows show ACC, F1, C-mAP, and C-AUROC; columns show the three datasets with concept labels and the five datasets with concept-region masks. All methods receive the dataset vocabulary; PGCM and EA-CBM learn from region masks and appear on the region datasets. Bars and whiskers show means and $\pm1$ sample standard deviations. NAB concept scores measure agreement with species-level field-guide relations. Higher is better.}
\label{fig:annotated_all}
\end{figure*}

\paragraph{With Concept Labels}
Across eight labeled datasets, each with a shared starting vocabulary, ProtoCBM fine-tunes the final encoder block and ranks first in mean ACC (Figure~\ref{fig:annotated_all}).
SL-CBM, Linear Probe, and PS-CBM follow, a fraction of a percentage point apart. All methods have low macro-F1 on imbalanced Derm7pt and CelebA.

Among methods evaluated on all eight datasets, Seq-CBM and Joint CBM lead in mean C-AUROC, followed by PCBM.
EA-CBM leads in mean C-AUROC and C-mAP on the five region-annotated datasets.
Text-similarity methods show weaker concept-label agreement, with LaBo and V2C-CBM yielding nearly identical scores under the same frozen CLIP scoring rule.
On NAB, ProtoCBM leads classification while its C-AUROC remains close to chance against the species-level field-guide targets (Figure~\ref{fig:annotated_all}).

\paragraph{Accuracy-Based Model Selection}
\label{sec:expt:selection}%
ProtoCBM's NAB result illustrates what selecting by validation ACC can overlook (Section~\ref{sec:expt:setup}). Its released objective averages the concept loss over 3,580 concepts, limiting each term's influence. The selected model achieves the highest NAB accuracy with near-chance C-AUROC.

For SL-CBM, the trade-off is directly measurable. On Pascal-Part, MonuMAI, and CelebA, validation ACC favors the smallest of the three concept-loss weights \(\{1,10,100\}\). Relative to larger weights, this choice gains a few percentage points in validation ACC while reducing validation C-AUROC by up to 0.32.
Thus, concept-label agreement depends on the selected configuration, and concept metrics should be reported alongside the selection criterion.

\subsection{Task 2: Concept Evidence Localization}
\label{sec:expt:localization}

A concept response can match its label even when the model uses cues outside the named region.
Task 2 tests whether attribution concentrates inside that region.
We evaluate about 224,000 positive image-concept pairs across five region-annotated datasets (D14--D18), mostly from NAB. %

\begin{figure}[!t]
\centering
\includegraphics[width=0.98\columnwidth]{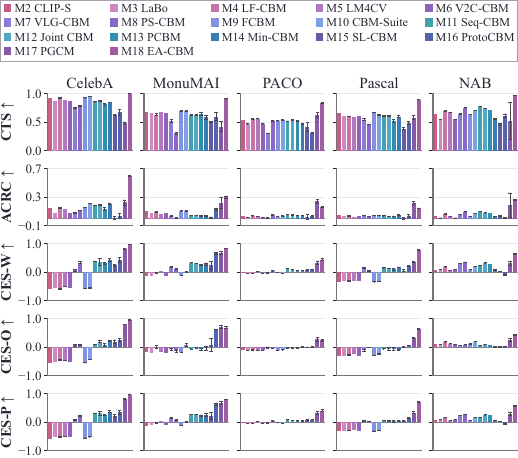}
\vspace{-0.5em}
\caption{\textbf{Localization and erasure specificity on the five datasets with concept-region masks (D14--D18).} 
The top two rows show CTS and ACRC from Grad-CAM at each model's last spatial layer before concept pooling. The bottom three show CES for within-object (CES-W), other-concept (CES-O), and pooled (CES-P) controls. 
ACRC above zero marks attribution concentrated beyond the uniform-area reference, and CES above zero marks a larger drop after erasing the named region than after erasing control regions of the same image. 
Bars show run means and whiskers show \(\pm1\) sample standard deviation. Panels share a vertical scale within each row. Higher values are better for all five metrics in every panel.}
\label{fig:region_evidence}
\vspace{-0.25em}
\end{figure}

PGCM and EA-CBM, both trained with region masks, show the strongest attribution concentration across the five datasets (Figure~\ref{fig:region_evidence}, top).
PGCM's NAB ACRC varies across runs as its Grad-CAM map is its slot region or empty, unlike HiResCAM (Section~\ref{sec:expt:robustness}); per-image analyses use the run where the two agree.
Classification accuracy also says little about localization quality. 
Across the five datasets, the mean Spearman correlation between ACC and ACRC rankings is \(-0.03\).
CelebA illustrates why area calibration matters. 
Faces fill the crop, so a box centered on the attribution peak often meets the named part, and CTS nears its ceiling for many methods. 
ACRC still distinguishes them because it accounts for the attribution a region would capture by area alone, which CTS does not (Section~\ref{sec:expt:robustness}).

\subsection{Concept-Specific Attribution Peaks}
\label{sec:expt:peaks}

\begin{figure}[!t]
\centering
\includegraphics[width=0.99\columnwidth]{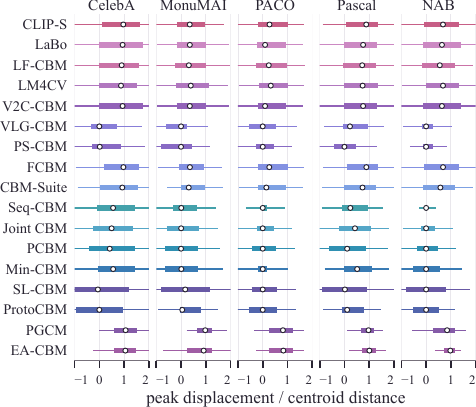}
\vspace{-0.5em}
\caption{\textbf{Attribution-peak displacement when the queried concept changes.} 
For two concepts in the same image whose region centroids are at least 20 pixels apart, we project the peak displacement onto the direction from the first centroid to the second and divide by the centroid distance.
``0'' denotes no shift along this axis, and ``1'' denotes a shift of one centroid separation toward the second region.
Dots mark medians, thick bars the interquartile range, and thin lines the 10th--90th percentiles.}
\label{fig:peak_displacement}
\vspace{-0.5em}
\end{figure}

Several concept masks can overlap the same salient part, giving each concept a high ACRC even when their attribution peaks coincide. 
To test whether attribution follows the queried concept, we measure how far the peak shifts toward a second annotated region in the same image (Figure~\ref{fig:peak_displacement}).

PGCM and EA-CBM show median shifts of roughly one centroid separation on all five datasets. 
Methods trained on image-level concept targets and those using patch pooling or prototypes generally show little directional shift on most datasets. 
Text-similarity methods shift partway toward the new target, approaching one centroid separation on Pascal-Part and CelebA, where the named parts are large and distinct. 
The consistent shifts for PGCM and EA-CBM reflect the additional location information supplied by region masks during training.

\begin{figure}[!t]
\centering
\includegraphics[width=0.99\columnwidth]{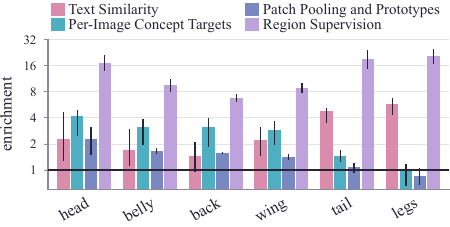}
\vspace{-0.5em}
\caption{\textbf{Attribution enrichment by NAB body part and method group.} 
For each method and part, enrichment is the mean attribution share inside the named regions divided by their mean fraction of image area. 
The belly category includes the breast, flanks, and vent. 
The line at one marks the uniform-attribution reference. 
Bars show the median across methods in each group, and whiskers show their range on a logarithmic scale.}
\label{fig:bodyparts}
\vspace{-0.25em}
\end{figure}

\subsection{Localized Evidence by Body Part}
\label{sec:expt:bodyparts}

Peak displacement measures how attribution changes with the query. 
NAB's fine-grained concept phrases also let us ask which anatomical regions attract the most attribution relative to their size. 
We compare \emph{enrichment} across method groups using phrases that name exactly one of six body parts, such as the head or tail (Figure~\ref{fig:bodyparts}).

Methods trained on per-image concept targets favor the head and back, while text-similarity methods favor the tail and legs. 
For patch-pooling and prototype methods, median enrichment stays within a factor of 2.3 of the uniform reference on every part. 
The region-supervised group has the highest median enrichment on all six parts. 
This breakdown reveals anatomical preferences associated with each training signal that a single dataset-wide localization score averages over all body parts and concepts.

\subsection{Task 3: Concept-Region Erasure}
\label{sec:expt:erasure}

After measuring where attribution concentrates, we test whether erasing the named region selectively suppresses the same concept response. 
CES measures how far the target-erased response lies below the control mean relative to control variability, accounting for shared shifts.

\paragraph{Erasure Specificity}
The mask-supervised methods EA-CBM and PGCM rank first and second, respectively, in pooled CES (CES-P) on all five datasets (Figure~\ref{fig:region_evidence}, bottom).
Methods trained on per-image concept targets have lower but consistently positive CES-P on Pascal-Part, MonuMAI, and CelebA. Other-concept controls give the strictest test.
On PACO-LVIS, Pascal-Part, and MonuMAI, most methods show greater relative suppression after erasing co-occurring concept regions than after target erasure (negative CES-O in Figure~\ref{fig:region_evidence}).

\paragraph{When Attribution and Erasure Disagree}
On Pascal-Part and CelebA, text-similarity methods' Grad-CAM peaks shift toward the newly queried region (Figure~\ref{fig:peak_displacement}), yet negative CES-P indicates greater relative suppression under control erasure. 
The mean Spearman rank correlation with CES-P is \(0.45\) for ACRC and \(-0.06\) for CTS (Section~\ref{sec:expt:ranking}).

\begin{figure}[!t]
\centering
\includegraphics[width=0.85\columnwidth]{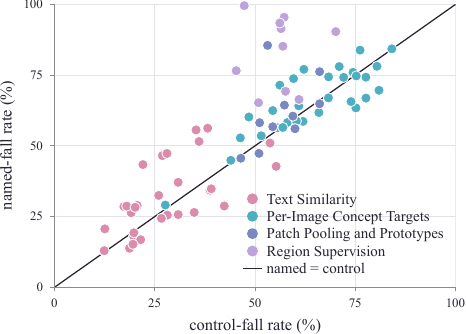}
\vspace{-0.75em}
\caption{\textbf{Frequency of concept-response decreases after target and control erasure.}
Each point represents one method on one region dataset, using pairs with at least three pooled controls. Above the diagonal, the named-fall rate (vertical) exceeds the control-fall rate (horizontal).}
\label{fig:erasure_responses}
\vspace{-0.25em}
\end{figure}

\subsection{Concept Responses under Erasure}
\label{sec:expt:erasure_responses}

CES can be positive even when target and control erasures both raise the response.
To show how often each intervention lowers it, Figure~\ref{fig:erasure_responses} reports two rates: the \emph{named-fall rate} is the fraction of image-concept pairs whose target-erased response falls below its original value, while the \emph{control-fall rate} uses each pair's mean response across pooled control erasures (at least three per pair).

Text-similarity methods cluster in the lower left, where responses often stay at or above their original values under either intervention. 
For most methods trained on per-image targets or using patch pooling, target erasure lowers the response on most pairs. 
Their points cluster near the diagonal because controls lower the response about as often. 
PGCM and EA-CBM consistently lie above the diagonal, and ProtoCBM also shows a pronounced gap on MonuMAI. 
Thus, target erasure alone would credit many methods for a decrease that is equally common under control erasure of the same image.

\subsection{Concept Correction}
\label{sec:expt:correction}

\begin{figure}[!t]
\centering
\includegraphics[width=0.94\columnwidth]{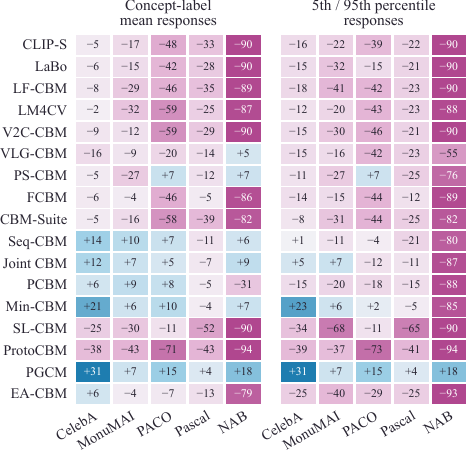}
\vspace{-0.75em}
\caption{\textbf{ACC change after concept correction (percentage points).}
Up to 10,000 training images per dataset provide label-conditional means (left) or 5th/95th percentiles for absence/presence (right).
PGCM uses binary labels. Blue marks gains and magenta losses.}
\label{fig:intervention}
\vspace{-0.25em}
\end{figure}

Erasure tests how removing visual evidence changes a concept response. 
Concept correction asks whether supplying the annotated concept values improves the class prediction~\cite{koh2020concept}. 
We replace all annotated responses of each test image simultaneously and pass the corrected vector through the method's trained concept-to-class predictor (Figure~\ref{fig:intervention}).

Mean correction raises ACC for Seq-CBM, Joint CBM, and Min-CBM except on Pascal-Part. PCBM gains on three datasets but loses 31 points on NAB.
PGCM gains 4--31 points on all five.
Mean replacement lowers ACC for all text-similarity methods, SL-CBM, and ProtoCBM, suggesting their classifiers use within-label response variation.
Percentile replacement~\cite{koh2020concept} lowers ACC for most continuous-response methods, by 55--94 points on NAB.
Setting many coordinates to extremes at once can yield combinations rarely seen in training, so correction results should report the replacement rule used.

\subsection{Concepts behind a Decision}
\label{sec:expt:decision}

\begin{figure}[!t]
\centering
\includegraphics[width=0.99\columnwidth]{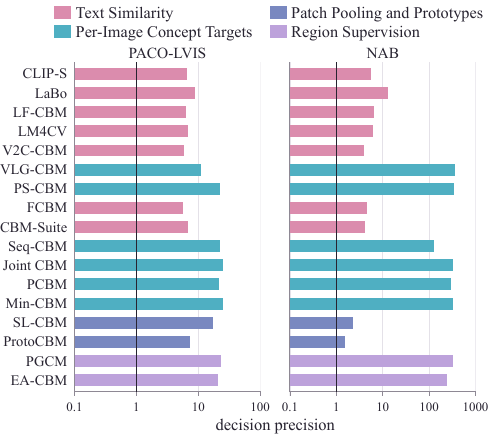}
\vspace{-0.5em}
\caption{\textbf{Visibility of the top five contributors to correct predictions.} 
Bars show decision precision on a log scale, with 1 denoting chance. For the MLP heads of Min-CBM and PGCM, a concept's contribution is the drop in the predicted-class logit when its response alone is reset to its mean. For an affine head, this equals the mean-centered linear contribution \(W_{\hat{y}_i,c}(z_{i,c}-\bar{z}_c)\).}
\label{fig:decision}
\end{figure}

To assess whether a prediction's strongest contributors are visible, we rank concepts scoring above their respective means by their positive contributions to the predicted-class logit.
For each correctly classified test image, decision precision divides the fraction of the top five annotated as present by the fraction present among all annotated concepts in that image, so chance equals 1 (Figure~\ref{fig:decision}).

With few annotated concepts present per image, PACO-LVIS and NAB clearly distinguish methods.
Both region-supervised methods and those trained on per-image concept targets score well above chance.
Text-similarity methods gain less. SL-CBM and ProtoCBM score near chance on NAB, consistent with their weak Task~1 concept-label agreement. 
On Pascal-Part, MonuMAI, and CelebA, positives are more prevalent, and all methods score only a few times the chance rate.

\begin{figure}[!t]
\centering
\includegraphics[width=0.99\columnwidth]{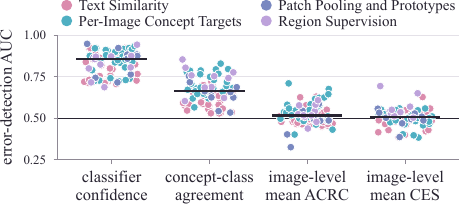}
\vspace{-0.5em}
\caption{\textbf{Image-level signals for detecting classification errors.} 
Each point shows error-detection AUC for one method-dataset pair using classifier confidence, concept-class agreement, mean ACRC, or mean CES. 
Bars mark medians, and the line at 0.5 denotes chance.}
\label{fig:signals}
\end{figure}

\subsection{Errors and Their Detection}
\label{sec:expt:errors}

Of the four image-level error signals in Figure~\ref{fig:signals}, classifier confidence (maximum softmax probability) performs best in nearly every comparison (median AUC \(\approx 0.86\)). 
Concept-class agreement, the correlation between concept responses and the predicted class's profile, reaches a median AUC of about 0.66. 
AUCs for mean ACRC and mean CES over each image's annotated concepts center near chance, indicating that spatial evidence weakly predicts whether the class prediction for an image is correct.

Roughly half or more of each method's NAB errors confuse species within a genus.
CelebA errors cluster among classes with similar concept profiles.
For most annotation-based methods, misclassifications can have plausible explanations because concept responses better match the predicted class profile than the true one.
On four of the five region datasets, nearly every test image receives at least one correct prediction. 
On CelebA, about a quarter receive none, and the rarest classes are seldom recognized.

\begin{figure*}[!t]
\centering
\includegraphics[width=1.0\textwidth]{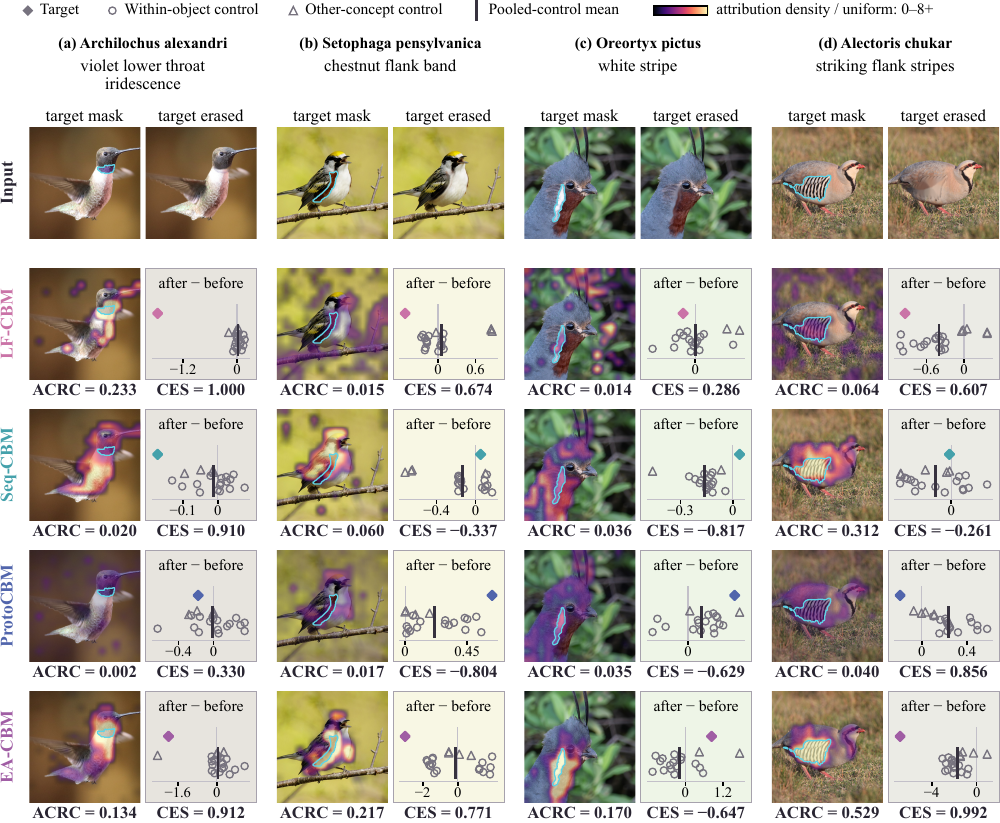}
\vspace{-1.75em}
\caption{\textbf{Localization and erasure for four NAB markings.}
The top row pairs each target mask with the target-erased image. Each method row shows attribution and ACRC (left) alongside response changes and pooled CES (right). 
Cyan contours mark targets on a shared attribution-density scale. 
Horizontal positions show after-minus-before changes in each model's units. Circles mark within-object controls and triangles mark other-concept controls. 
A target diamond left of the pooled-control mean (dark line) indicates positive CES. Vertical offsets separate markers.}
\label{fig:nab_case_grid}
\end{figure*}

\subsection{Case Studies of Concept Grounding on NAB}
\label{sec:expt:case}

For an individual concept response, attribution and erasure answer complementary questions. 
Figure~\ref{fig:nab_case_grid} pairs the two measurements for four NAB markings whose removal preserves the bird's overall shape. 
Each training signal in Section~\ref{sec:expt:setup} has one representative. LF-CBM uses text similarity, Seq-CBM learns from per-image concept targets, ProtoCBM matches patches to prototypes, and EA-CBM learns from annotated region masks.

For the violet throat iridescence in (a), LF-CBM and EA-CBM concentrate attribution on the marking, and target erasure lowers their responses more than control erasure. Seq-CBM also shows strong erasure specificity despite diffuse attribution over the bird. 
For the chestnut flank band in (b), only EA-CBM shows clear concentration on the band. Seq-CBM and ProtoCBM both give higher responses after target erasure than after control erasure on average.

The white stripe in (c) shows why both measurements matter. EA-CBM localizes the stripe, yet its response rises when the stripe is erased (CES \(-0.647\)). 
The flank stripes in (d) depict both directions of disagreement on the same image. 
Seq-CBM concentrates on the stripes but responds more strongly to control erasure (ACRC \(0.312\), CES \(-0.261\)). ProtoCBM shows little concentration but strong target-specific suppression (ACRC \(0.040\), CES \(0.856\)). 
Across the four cases, EA-CBM localizes every marking and shows positive erasure specificity in three.

\subsection{Method Rankings Across Metrics and Backbones}
\label{sec:expt:ranking}

\begin{figure*}[!t]
\centering
\includegraphics[width=0.98\textwidth]{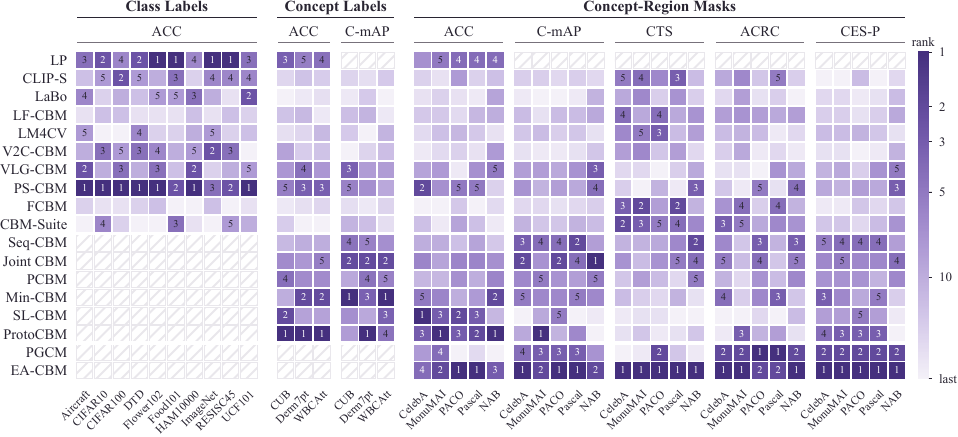}
\vspace{-0.75em}
\caption{\textbf{Rankings of 18 methods by dataset and metric.}
Each column ranks eligible methods (1 is best). Darker cells indicate better ranks, with ranks 1--5 numbered. 
The 10 datasets with class labels alone report ACC, the 3 with concept labels add C-mAP, and the 5 with region masks further add CTS, ACRC, and pooled CES (CES-P). 
Hatching marks ineligible comparisons. Linear Probe has no concept responses, and annotation-based CBMs require concept labels.} %
\label{fig:ranking}
\vspace{-0.25em}
\end{figure*}

The leading method depends on the task and the available annotations (Figure~\ref{fig:ranking}). 
PS-CBM ranks first or ties for first in ACC on seven of the ten datasets with class labels only. 
Across the eight datasets with concept labels, ProtoCBM achieves the highest mean ACC, while methods trained with concept labels or region masks lead in C-mAP.

On all five region datasets, EA-CBM and PGCM hold the top two ACRC ranks. EA-CBM leads CTS and CES-P, with PGCM second in CES-P. 
Among methods trained without region masks, most remaining top ranks go to text-similarity methods for CTS and to ProtoCBM and Seq-CBM for CES-P. 
Selecting a method for localization therefore requires a separate check of erasure specificity.
Localization rankings also depend on the backbone. 
Switching from CLIP ViT-L/14 to RN50 changes localization rankings while largely preserving those for accuracy, bottleneck efficiency, vocabulary selectivity, concept prediction, and erasure (Appendix~\ref{sec:appendix:rn50}).

\begin{figure}[!t]
\centering
\includegraphics[width=0.98\columnwidth]{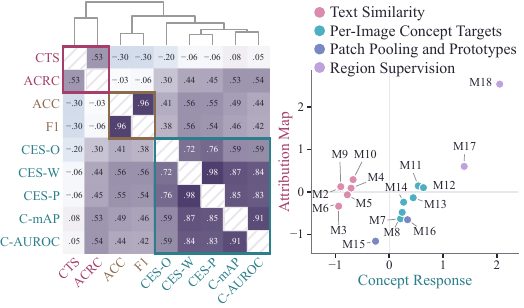}
\vspace{-1.0em}
\caption{\textbf{Metric agreement and relative method performance on five region datasets.}
The left heatmap shows pairwise Spearman correlations of method rankings, averaged over datasets.
The tree clusters metrics by these correlations into the boxed classifier-output, concept-response, and attribution-map groups. 
The right panel plots mean standardized concept-response and attribution-map scores for M2--M18 (Section~\ref{sec:cbmbench:methods}). Zero marks the across-method mean of each standardized group score.}
\label{fig:metric_groups}
\vspace{-0.5em}
\end{figure}

\paragraph{Agreement Among Metrics}
To identify which metrics rank methods similarly, we compute Spearman's \(\rho\) for each metric pair across the 17 concept-producing methods within each region dataset. 
Hierarchical clustering of the mean correlations yields three groups (Figure~\ref{fig:metric_groups}, left):
\begin{itemize}[left=1pt,nolistsep] %
  \item \textbf{Classifier Output}: ACC and F1 measure classification performance and give closely aligned rankings across datasets (\(\rho=0.96\)).
  
  \item \textbf{Concept Response}: C-mAP and C-AUROC measure agreement with concept labels. CES-W, CES-O, and CES-P measure suppression after target erasure relative to within-object, other-concept, and pooled controls, respectively. All within-group correlations are at least \(0.58\).
  
  \item \textbf{Attribution Map}: CTS tests whether a box around the attribution peak overlaps the target, and ACRC measures attribution concentration relative to target area. Their rankings agree moderately on average across region datasets (\(\rho=0.53\)).
\end{itemize}

\paragraph{Method Performance Across Metric Groups}
Mean correlations between groups range from \(-0.17\) to \(0.48\). We standardize each metric across methods within each dataset, then average within groups and across datasets (Figure~\ref{fig:metric_groups}, right).
EA-CBM and PGCM lead in both concept-response and attribution-map scores. 
Text-similarity methods score lowest on responses and near average on maps, while methods trained on per-image targets score higher on responses and at or below average on maps. SL-CBM, among the most accurate classifiers, ranks last on attribution maps.
On Pascal-Part, Seq-CBM and EA-CBM achieve similar C-AUROC (\(0.964\) and \(0.978\)) but differ markedly in CES-P (\(0.06\) and \(0.71\)). A full evaluation should cover all three metric groups and assess both label agreement and erasure specificity within the concept-response group (Figure~\ref{fig:metric_groups}).

\subsection{Benchmark Robustness}
\label{sec:expt:robustness}

Finally, we test whether evidence rankings persist when the measurement protocol changes. We hold 17 concept-producing models fixed in all comparisons on PACO-LVIS and NAB. 
Table~\ref{tab:protocol_robustness} reports rank agreement under changes to attribution, erasure, and control geometry. Table~\ref{tab:nab_annotation_robustness} reports both rank and score agreement under stricter NAB annotation selection.

\begin{table}[t]
\centering
\small
\setlength{\tabcolsep}{4pt}
\renewcommand{\arraystretch}{1.3}
\caption{\textbf{Method ranking stability under protocol changes.} 
Spearman's \(\rho\) and Kendall's \(\tau_b\) measure agreement with the reference rankings (higher is better). 
HiResCAM replaces Grad-CAM, and Gaussian blur replaces Telea inpainting. Both geometry checks limit control-to-target area ratios to \([0.5,2]\), with or without a 10~px minimum gap between dilated target and control boundaries. CES uses pooled within-object and other-concept controls.}
\label{tab:protocol_robustness}
\vspace{-0.5em}
\resizebox{\linewidth}{!}{%
\begin{tabular}{llccc}
\toprule
\textbf{Alternative Setting} & \textbf{Dataset} & \textbf{Metric} & \(\boldsymbol{\rho}\uparrow\) & \(\boldsymbol{\tau_b}\uparrow\) \\
\midrule
\rowcolor{black!6}\textbf{HiResCAM} & PACO-LVIS & ACRC & 0.691 & 0.574 \\
\textbf{Gaussian Blur} & PACO-LVIS & CES & 0.914 & 0.824 \\
\midrule
\rowcolor{black!6}\textbf{Area Ratio \([0.5,2]\)}    & NAB & CES & 0.995 & 0.971 \\
\textbf{Area Ratio \([0.5,2]\)}    & PACO-LVIS & CES & 0.995 & 0.971 \\
\rowcolor{black!6}\textbf{Area Ratio + 10 px Buffer} & NAB & CES & 0.968 & 0.897 \\
\textbf{Area Ratio + 10 px Buffer} & PACO-LVIS & CES & 0.988 & 0.941 \\
\bottomrule
\end{tabular}}
\end{table}

\paragraph{Attribution Method}
Grad-CAM spatially averages each channel's gradients, while HiResCAM sums channel-wise local activation-gradient products~\cite{draelos2021hirescam}.
Across all 13,866 PACO-LVIS pairs, both rank PGCM and EA-CBM in the top two for ACRC (Spearman's \(\rho=0.691\), Kendall's \(\tau_b=0.574\) over 17 methods). 
Spatial averaging dilutes attribution under location-dependent pooling in SL-CBM (attention), ProtoCBM (max), and PGCM (slot regions); excluding these three methods lifts \(\rho\) to \(0.877\). 
For 21\% of pairs, background patches make PGCM's mean slot-region gradient negative, yielding empty Grad-CAM maps, while HiResCAM still captures the named part (mean ACRC \(0.38\)). 
EA-CBM yields identical maps for both, as its concept score is the spatial mean of its evidence map, which both methods recover.

\paragraph{Erasure Operator}
We compare Telea inpainting with Gaussian blur using identical target and control regions, mask dilation, and boundary feathering. The paired comparison covers 11,035 PACO-LVIS pairs with at least four pooled controls per pair, compared with three in the main evaluation. The CES-P rankings agree closely (\(\rho=0.914\)), with EA-CBM first and PGCM second under both operators.

\paragraph{Control Geometry}
Across 2,532,429 controls on NAB and PACO-LVIS, every dilated control mask is disjoint from its dilated target. Restricting the control-to-target area ratio to \([0.5,2]\) retains 94.3\% of eligible NAB pairs and 98.3\% of eligible PACO-LVIS pairs. 
We recompute CES-P using all remaining controls for each pair with at least three. 
To account for feathering beyond the dilated masks, we then add a 10-pixel gap between their hard boundaries. Under both restrictions, EA-CBM remains first on both datasets, and the rankings of all 17 methods stay close to the original ones (\(\rho\geq0.968\)).

\paragraph{Area and Control References}
Within methods, target area correlates positively with attribution share (\(0.43 \leq \rho \leq 0.92\)), supporting ACRC's area calibration.
Mean absolute response changes under control erasure are 14\%--76\% of those under target erasure, motivating matched controls for CES. 
Within-method correlations between ACRC and CES-P across image--concept pairs (\(-0.01\leq\rho\leq0.47\)) show that attribution concentration and erasure specificity can diverge across pairs.

\begin{table}[t]
\centering
\small
\setlength{\tabcolsep}{5pt}
\renewcommand{\arraystretch}{1.3}
\caption{\textbf{Rank and score stability across NAB annotation subsets.} 
For the methods in Section~\ref{sec:expt:robustness}, we compare subset and full-set rankings (Spearman's \(\rho\)) and per-method mean scores (Lin's CCC). Higher is better. Acceptance-rate thresholds follow fallback exclusion. CES uses the same pooled control regions in every subset.}
\label{tab:nab_annotation_robustness}
\vspace{-0.5em}
\begin{tabular}{lcccc}
\toprule
\multirow[l]{2.5}{*}{\textbf{Annotation Subset}} & \multicolumn{2}{c}{\textbf{ACRC}} & \multicolumn{2}{c}{\textbf{CES}} \\
\cmidrule(lr){2-3}\cmidrule(l){4-5}
& \(\boldsymbol{\rho}\uparrow\) & \textbf{CCC $\uparrow$} & \(\boldsymbol{\rho}\uparrow\) & \textbf{CCC $\uparrow$} \\
\midrule
\rowcolor{black!6}\textbf{No Fallback} & 0.968 & 0.997 & 0.995 & 0.999 \\
\textbf{Acceptance \(\geq 0.8\)} & 0.956 & 0.995 & 0.995 & 0.996 \\
\rowcolor{black!6}\textbf{Acceptance \(\geq 0.9\)} & 0.953 & 0.996 & 1.000 & 0.990 \\
\textbf{Acceptance \(=1.0\)} & 0.953 & 0.993 & 0.993 & 0.982 \\
\bottomrule
\end{tabular}
\end{table}

\paragraph{NAB Annotation Selection}
We recompute ACRC and CES-P on nested subsets of the frozen NAB test annotations, holding attribution and erasure settings and pooled control regions fixed. Spearman's \(\rho\) measures agreement with full-set rankings. Lin's concordance correlation coefficient (CCC) measures agreement with full-set method scores, penalizing differences in mean and scale~\cite{lin1989concordance}.
Fallback exclusion alone retains 82.0\% of localization pairs and 83.7\% of CES-eligible pairs, with the closest score agreement (CCC \(0.997\) for ACRC and \(0.999\) for CES-P). We then filter selected queries by minimum empirical acceptance rate (\(0.8\), \(0.9\), or \(1.0\)). The strictest subset retains 48.5\% of all localization pairs across 657 species, with mean absolute changes from full-set scores of \(0.006\) for ACRC and \(0.024\) for CES-P. Rankings remain stable across subsets (\(\rho\geq0.953\)), with EA-CBM ranked first on both metrics throughout.

\section{Recommendations}
\label{sec:recommendations}

The task results, follow-up analyses, and rankings in Figure~\ref{fig:ranking} show that the preferred CBM depends on the available annotations and whether its concepts must support recognition, inspection, correction, or spatial grounding of concept evidence.

\paragraph{Choosing a CBM}
Without concept annotations, learned projections onto vision-language targets can combine competitive accuracy with compact bottlenecks. 
PS-CBM, trained on generated binary concept targets, leads or ties for first in ACC on seven of ten datasets (Section~\ref{sec:expt:classification}). 
Across the eight concept-labeled datasets, ProtoCBM fine-tunes the final encoder block and achieves the highest mean ACC. 
Check its concept-label agreement on the target dataset before using its responses to explain predictions (Section~\ref{sec:expt:selection}).

For concept inspection and correction, favor label-supervised Seq-CBM, Joint CBM, PCBM, or Min-CBM. 
The first two lead in mean C-AUROC among methods evaluated on all eight labeled datasets. 
All four exceed chance in citing concepts labeled present in correct predictions, show positive CES-P on Pascal-Part, MonuMAI, and CelebA, and gain ACC from concept-label mean correction on CelebA, MonuMAI, and PACO-LVIS (Sections~\ref{sec:expt:decision} and~\ref{sec:expt:correction}).

For spatial grounding when masks are available, EA-CBM and PGCM occupy the top two ACRC ranks on all five region datasets. EA-CBM leads in CTS and CES-P. 
PGCM ranks second in CES-P and gains accuracy on all five datasets when its binary concepts are corrected (Sections~\ref{sec:expt:correction} and~\ref{sec:expt:ranking}).

\paragraph{Designing CBMs}
Use available region masks to supervise each concept's spatial evidence and contrast its named region with other parts of the same object. 
Region-supervised methods achieve the strongest erasure specificity. 
On PACO-LVIS, Pascal-Part, and MonuMAI, most methods show greater relative suppression after erasing a co-occurring concept region than after erasing the target (Sections~\ref{sec:expt:erasure} and~\ref{sec:expt:erasure_responses}). 
During model selection, track concept-label agreement alongside validation ACC. 
Maximizing ACC alone favors SL-CBM's weakest tested concept-loss weight and selects a ProtoCBM with near-chance C-AUROC on NAB (Section~\ref{sec:expt:selection}).

\paragraph{Evaluating CBMs}
Report localization and erasure specificity together because they can rank methods differently.
On Pascal-Part and CelebA, text-similarity methods' attribution peaks shift toward the queried region despite greater relative suppression under control erasure (Section~\ref{sec:expt:erasure}).
Check whether different concepts in the same image share an attribution peak, and report localization by object part to reveal which parts each method group favors (Sections~\ref{sec:expt:peaks} and~\ref{sec:expt:bodyparts}).
Evaluate on the deployment backbone. Switching from ViT-L/14 to RN50 changes localization rankings while largely preserving those for accuracy, bottleneck efficiency, vocabulary selectivity, concept prediction, and erasure (Section~\ref{sec:expt:ranking}).

For correction tests, state the replacement rule. Simultaneously setting annotated responses to their 5th percentile for absence or 95th for presence generally lowers ACC for continuous bottlenecks (Section~\ref{sec:expt:correction}). 
Use classifier confidence to flag likely errors and ACRC and CES to audit the spatial evidence for individual concept responses (Section~\ref{sec:expt:errors}). 
Report per-dataset results alongside averages because the leaders in classification and concept prediction vary from dataset to dataset (Figure~\ref{fig:ranking}).

\section{Conclusion}
\label{sec:conclusion}

Trust in a CBM's human-readable concepts depends on whether the responses used for classification track the visual properties those concepts name.
CBMBench tests this premise by comparing 16 CBMs and 2 predictive references across 18 datasets at 3 annotation levels for image classification, concept evidence localization, and concept-region erasure.
ACRC compares a named region's attribution share with its share of image area. CES compares changes in the same concept response after target and matched control erasures within an image. NAB provides 1.4 million automatically generated concept masks for fine-grained bird attributes and markings.
Mask-supervised CBMs lead in localization and erasure specificity on all 5 region-annotated datasets.
With per-image concept targets, erasing controls lowers responses nearly as often as erasing targets. Other CBMs can classify accurately with little attribution on named regions, making accuracy a poor guide to localization.
Localization and erasure rankings can differ, and localization rankings change from ViT-L/14 to RN50 while the other rankings remain largely stable. On NAB, the ProtoCBM selected by validation ACC ranks first in test ACC despite near-chance concept discrimination.

For CBM selection, design, and evaluation, measure classification accuracy and test each concept response's dependence on its named evidence using the intended backbone. 
CBMBench's datasets, metrics, and protocol support these tests for new CBMs, and NAB's annotation approach can extend region-supervised training and evidence evaluation to other fine-grained domains.
\section*{Acknowledgments}
This work was supported by the New Generation Artificial Intelligence-National Science and Technology Major Project (2025ZD0123302), the National Natural Science Foundation of China (NSFC) under Grant Nos. U24B20174 and U25B6003, and the Guangdong Major Project of Basic Research (2026B0303000005).

\bibliographystyle{IEEEtranS}
\bibliography{main}

\setcounter{table}{0}
\setcounter{figure}{0}
\renewcommand{\thetable}{A\arabic{table}}
\renewcommand{\theHtable}{appendix.\arabic{table}}
\renewcommand{\thefigure}{A\arabic{figure}}
\renewcommand{\theHfigure}{appendix.\arabic{figure}}
\makeatletter
\setlength{\@fptop}{0pt}\setlength{\@dblfptop}{0pt}
\makeatother
\setlength{\floatsep}{1.0em}\setlength{\dblfloatsep}{1.0em}

\appendix

\section{Benchmark Release}
\label{sec:appendix:release}

Upon acceptance, we will release the CBMBench evaluation code and the versions of all 18 datasets in this study, including NAB (Section~\ref{sec:cbmbench:datasets}).
Researchers can then evaluate a new CBM using the same data splits and metrics and compare its scores directly with those reported for the 16 CBMs and two predictive references in this paper (Section~\ref{sec:cbmbench:methods}).

\paragraph{Images and Partitions}
For each dataset, the release lists the source image IDs separately for the training, validation, and test splits. 
For NAB, these IDs are Macaulay Library catalog numbers~\cite{sullivan2014ebird}. 
The accompanying scripts reconstruct the benchmark inputs from the original images and generate the object crops used for PACO-LVIS and Pascal-Part.

\paragraph{Annotations}
The release includes class labels for all 18 datasets. 
For the ten datasets without concept annotations, we provide the concept vocabularies used by individual methods. 
For each of the other eight, we provide the dataset vocabulary and the available concept targets for each image. 
Five of these eight also include a region mask for every annotated image--concept pair.
For NAB, we release the field-guide relations that assign each image the concept labels of its species, along with all 1,400,771 automatically generated masks that locate concept evidence in individual images.

\paragraph{Evaluation Code}
The code runs Tasks~1--3 (Section~\ref{sec:cbmbench:tasks}) and computes metrics E1--E10 (Section~\ref{sec:cbmbench:metrics}) where applicable. 
To satisfy the interface in Section~\ref{sec:preliminaries}, a CBM must specify each concept's meaning in text and expose one scalar response per concept. 
The classifier must predict the class using only the vector of these responses, and the image-to-concept mapping must allow them to be recomputed after an image intervention.
For direct comparison with our results, the code follows the procedures in Section~\ref{sec:expt:setup} for computing attribution maps, selecting control regions, and erasing target and control regions. 
Appendix~\ref{sec:appendix:implementation} provides the training settings for the CLIP ViT-L/14 experiments.

\section{Implementation Details}
\label{sec:appendix:implementation}

For each eligible combination of method, backbone, and dataset, we keep the selected configuration fixed across three training runs, each with a different random seed. 
We evaluate each resulting model once on the test split (Section~\ref{sec:expt:setup}).

\paragraph{Configuration Selection}
We start from each method's released settings and retain them unless validation favors a change. 
Since the original studies cover only some benchmark datasets and backbones, we use a previously recorded validation choice when a released value is unavailable. 
If neither value is available, we apply one rule per method across datasets for thresholds and sizes, including concept cutoffs (Tables~\ref{tab:app:hyper:d1} and~\ref{tab:app:hyper:d2}).

For each remaining learning rate, weight decay, or loss weight, we search with one seed. Given a value \(v\) for which training converges, we test \(v/5\), \(v\), and \(5v\), along with values used by the same method on the other backbone or on datasets in the same group. We extend the range once if the best candidate lies at either endpoint of the grid.

Before adopting a searched value or changing a released value, we compare the proposed and starting configurations over three seeds. 
We favor the configuration with higher mean validation ACC only if the difference exceeds the larger of the two sample standard deviations. 
If ACC does not separate the configurations, we apply the same rule to mean validation macro-F1 using its corresponding standard deviations. 
If neither metric separates them, a searched setting takes the most frequent value among the related configurations, with ties resolved in favor of the starting value.

\paragraph{Predictive References}
The Linear Probe and CLIP-S both predict the image class using \(\ell_2\)-regularized multinomial logistic regression. 
The Linear Probe uses the frozen image embedding directly. CLIP-S uses a vector of concept scores, each computed as the cosine similarity between the image embedding and the text embedding of one concept.

\paragraph{Hyperparameters}
For CLIP ViT-L/14, we report the training settings for each eligible method and dataset. 
Table~\ref{tab:app:hyper:d1} covers the ten datasets without concept annotations, and Table~\ref{tab:app:hyper:d2} covers the eight datasets with concept annotations. The corresponding CLIP RN50 training settings are not listed in the two tables of this arXiv preprint for brevity.

\begin{table*}[!t]
\centering
\scriptsize
\renewcommand{\arraystretch}{1.02}
\setlength{\tabcolsep}{1.5pt}
\caption{\textbf{Training settings with CLIP ViT-L/14 on the ten datasets without concept annotations (D1--D10).} Each block gives one method, one row per parameter, and each column gives the value used on one dataset. A parameter name starts with its training stage where the method trains in stages: CBL is the concept bottleneck layer, and Head is the classifier on the concepts. LR, WD, and BS denote learning rate, weight decay, and batch size; $\lambda$ is the sparsity penalty; and SAGA is the GLM-SAGA solver. Off indicates that early stopping is disabled. Dashes (--) mark settings that do not apply.}
\label{tab:app:hyper:d1}
\begin{tabular*}{\textwidth}{@{\extracolsep{\fill}}ll*{10}{c}@{}}
\toprule
\textbf{Method} & \textbf{Parameter} & \textbf{Aircraft} & \textbf{CIFAR10} & \textbf{CIFAR100} & \textbf{DTD} & \textbf{Flower102} & \textbf{Food101} & \textbf{HAM10000} & \textbf{ImageNet} & \textbf{RESISC45} & \textbf{UCF101} \\
\midrule
\multirow{3}{*}{\textbf{Linear Probe}} & Solver & L-BFGS & L-BFGS & L-BFGS & L-BFGS & L-BFGS & L-BFGS & L-BFGS & AdamW$^\dagger$ & L-BFGS & L-BFGS \\
 & C & 1 & 0.01 & 0.01 & 1 & 10,000 & 0.01 & 1 & -- & 1 & 10,000 \\
 & Max iterations & 10,000 & 10,000 & 10,000 & 10,000 & 10,000 & 10,000 & 10,000 & -- & 10,000 & 10,000 \\
\midrule
\multirow{4}{*}{\textbf{CLIP-score}} & Solver & L-BFGS & L-BFGS & L-BFGS & L-BFGS & L-BFGS & L-BFGS & L-BFGS & AdamW$^\dagger$ & L-BFGS & L-BFGS \\
 & Concepts & 149 & 143 & 892 & 170 & 265 & 380 & 21 & 4,751 & 648 & 1,094 \\
 & C & 10,000 & 100 & 100 & 100 & $10^{6}$ & 100 & $10^{6}$ & -- & 100 & 10,000 \\
 & Max iterations & 5,000 & 10,000 & 10,000 & 5,000 & 10,000 & 10,000 & 10,000 & -- & 5,000 & 5,000 \\
\midrule
\multirow{5}{*}{\textbf{LaBo}} & Concepts per class & 50 & 30 & 50 & 50 & 50 & 50 & 50 & 50 & 50 & 50 \\
 & Optimizer & Adam & Adam & Adam & Adam & Adam & Adam & Adam & Adam & Adam & Adam \\
 & LR & $5{\times}10^{-5}$ & $10^{-4}$ & $10^{-5}$ & $10^{-4}$ & $10^{-5}$ & $10^{-5}$ & $5{\times}10^{-4}$ & $5{\times}10^{-4}$ & $5{\times}10^{-5}$ & $10^{-5}$ \\
 & Max epochs & 50,000 & 50,000 & 50,000 & 50,000 & 50,000 & 50,000 & 50,000 & 10,000 & 50,000 & 50,000 \\
 & Patience (checks) & 200 & 200 & 200 & 200 & 200 & 200 & 200 & 60 & 200 & 200 \\
\midrule
\multirow{5}{*}{\textbf{LF-CBM}} & CBL LR & $10^{-3}$ & $10^{-3}$ & $10^{-3}$ & $10^{-3}$ & $10^{-3}$ & $10^{-3}$ & $10^{-3}$ & $10^{-3}$ & $10^{-3}$ & $10^{-3}$ \\
 & CBL max steps & 5,000 & 5,000 & 5,000 & 5,000 & 5,000 & 5,000 & 5,000 & 1,000 & 5,000 & 5,000 \\
 & Head solver & SAGA & SAGA & SAGA & SAGA & SAGA & SAGA & SAGA & SAGA & SAGA & SAGA \\
 & Head $\lambda$ & $2{\times}10^{-4}$ & $2{\times}10^{-4}$ & $2{\times}10^{-4}$ & $2{\times}10^{-4}$ & $2{\times}10^{-4}$ & $2{\times}10^{-4}$ & $2{\times}10^{-4}$ & $10^{-4}$ & $2{\times}10^{-4}$ & $2{\times}10^{-4}$ \\
 & Head max iterations & 15,000 & 15,000 & 15,000 & 15,000 & 15,000 & 15,000 & 15,000 & 80 & 15,000 & 15,000 \\
\midrule
\multirow{5}{*}{\textbf{LM4CV}} & Concepts & 500 & 50 & 500 & 235 & 501 & 505 & 35 & 5,000 & 225 & 505 \\
 & Head solver & Adam & Adam & Adam & Adam & Adam & Adam & Adam & Adam & Adam & Adam \\
 & Head LR & 0.01 & 0.01 & 0.01 & 0.01 & $10^{-3}$ & 0.01 & 0.01 & $1.2{\times}10^{-4}$ & 0.01 & 0.01 \\
 & Head WD & 0 & 0 & 0 & 0 & 0 & 0 & 0 & 0 & 0 & 0 \\
 & Head max epochs & 5,000 & 5,000 & 5,000 & 20,000 & 20,000 & 5,000 & 5,000 & 4,000 & 20,000 & 5,000 \\
\midrule
\multirow{6}{*}{\textbf{V2C-CBM}} & Concepts per class & 50 & 50 & 50 & 50 & 25 & 50 & 50 & 50 & 50 & 50 \\
 & Optimizer & Adam & Adam & Adam & Adam & Adam & Adam & Adam & Adam & Adam & Adam \\
 & LR & $5{\times}10^{-6}$ & $5{\times}10^{-4}$ & $2{\times}10^{-6}$ & $10^{-4}$ & $5{\times}10^{-6}$ & $10^{-5}$ & $5{\times}10^{-4}$ & $5{\times}10^{-6}$ & $5{\times}10^{-5}$ & $10^{-4}$ \\
 & Max epochs & $10^{5}$ & 15,000 & 10,000 & 15,000 & 20,000 & 5,000 & $10^{5}$ & 1,000 & 15,000 & 50,000 \\
 & Min epochs & 5,000 & -- & -- & -- & -- & -- & 5,000 & -- & -- & -- \\
 & Patience (checks) & 300 & off & off & off & off & off & 300 & off & off & off \\
\midrule
\multirow{8}{*}{\textbf{VLG-CBM}} & Confidence threshold & 0.15 & 0.15 & 0.15 & 0.15 & 0.15 & 0.15 & 0.15 & 0.15 & 0.15 & 0.15 \\
 & CBL optimizer & Adam & Adam & Adam & Adam & Adam & Adam & Adam & Adam & Adam & Adam \\
 & CBL crop prob. & 0 & 0 & 0 & 0 & 0 & 0 & 0.4 & 0 & 0 & 0 \\
 & CBL LR & $5{\times}10^{-4}$ & $5{\times}10^{-4}$ & $5{\times}10^{-4}$ & $5{\times}10^{-4}$ & $5{\times}10^{-4}$ & $5{\times}10^{-4}$ & $5{\times}10^{-4}$ & $5{\times}10^{-4}$ & $5{\times}10^{-4}$ & $5{\times}10^{-4}$ \\
 & CBL max epochs & 40 & 40 & 100 & 15 & 40 & 40 & 100 & 5 & 100 & 40 \\
 & CBL patience (epochs) & off & off & 30 & off & off & off & off & off & off & off \\
 & Head $\lambda$ & $7{\times}10^{-4}$ & $7{\times}10^{-4}$ & $7{\times}10^{-4}$ & $7{\times}10^{-4}$ & $7{\times}10^{-4}$ & $7{\times}10^{-4}$ & $7{\times}10^{-4}$ & 0 & $7{\times}10^{-4}$ & $7{\times}10^{-4}$ \\
 & Head max iterations & 2,000 & 2,000 & 2,000 & 50,000 & 2,000 & 2,000 & 50,000 & 100 & 50,000 & 2,000 \\
\midrule
\multirow{8}{*}{\textbf{PS-CBM}} & Confidence threshold & 0.2 & 0.2 & 0.2 & 0.2 & 0.2 & 0.2 & 0.2 & 0.2 & 0.2 & 0.2 \\
 & Independence K & 5 & 5 & 5 & 5 & 5 & 5 & 5 & 5 & 5 & 5 \\
 & Merge threshold & 0.9998 & 0.9999 & 0.9997 & 0.9996 & 0.9996 & 0.9996 & 0.9996 & 0.9997 & 0.9998 & 0.9997 \\
 & CBL max steps & 20,000 & 10,000 & 20,000 & 5,000 & 30,000 & 20,000 & $10^{5}$ & -- & 5,000 & 20,000 \\
 & CBL max epochs & -- & -- & -- & -- & -- & -- & -- & 30 & -- & -- \\
 & Head solver & SAGA & SAGA & SAGA & SAGA & SAGA & SAGA & SAGA & SAGA & SAGA & SAGA \\
 & Head $\lambda$ & $7{\times}10^{-4}$ & $7{\times}10^{-4}$ & $7{\times}10^{-4}$ & $7{\times}10^{-4}$ & $2{\times}10^{-4}$ & $7{\times}10^{-4}$ & $7{\times}10^{-4}$ & $10^{-4}$ & $7{\times}10^{-4}$ & $7{\times}10^{-4}$ \\
 & Head max iterations & 10,000 & 10,000 & 10,000 & 10,000 & 10,000 & 10,000 & 50,000 & 800 & 10,000 & 10,000 \\
\midrule
\multirow{7}{*}{\textbf{FCBM}} & CBL LR & $10^{-3}$ & $10^{-3}$ & $10^{-3}$ & $10^{-3}$ & $10^{-3}$ & $10^{-3}$ & $10^{-3}$ & $10^{-3}$ & $10^{-3}$ & $10^{-3}$ \\
 & CBL max epochs & 5,000 & 5,000 & 5,000 & 5,000 & 5,000 & 5,000 & 5,000 & 5,000 & 5,000 & 5,000 \\
 & CBL patience (checks) & 5 & 5 & 5 & 5 & 5 & 5 & 5 & 1 & 5 & 5 \\
 & Head activation budget & 149 & 30 & 892 & 170 & 265 & 380 & 141 & 30 & 648 & 1,094 \\
 & Head LR & $10^{-3}$ & $10^{-3}$ & $10^{-3}$ & $10^{-3}$ & $10^{-3}$ & $10^{-3}$ & $10^{-3}$ & $10^{-3}$ & $10^{-3}$ & $10^{-3}$ \\
 & Head WD & 0 & 0 & 0 & 0 & 0 & 0 & 0 & 0 & 0 & 0 \\
 & Head max epochs & 12,000 & 5,000 & 12,000 & 12,000 & 12,000 & 12,000 & 30,000 & 5,000 & 12,000 & 12,000 \\
\midrule
\multirow{5}{*}{\textbf{CBM-Suite}} & Teacher max epochs & 100 & 100 & 100 & 100 & 100 & 100 & 100 & 100 & 100 & 100 \\
 & CBL max steps & 1,000 & 1,000 & 1,000 & 1,000 & 1,000 & 1,000 & 1,000 & 1,000 & 1,000 & 1,000 \\
 & Head distillation weight & 1 & 1 & 1 & 1 & 1 & 1 & 1 & 1 & 1 & 1 \\
 & Head $\lambda$ & $10^{-4}$ & $10^{-4}$ & $10^{-4}$ & $10^{-4}$ & $10^{-4}$ & $10^{-4}$ & $10^{-4}$ & $10^{-4}$ & $10^{-4}$ & $10^{-4}$ \\
 & Head max epochs & 100 & 100 & 100 & 100 & 100 & 100 & 100 & 100 & 100 & 100 \\
\bottomrule
\end{tabular*}\par\vspace{2pt}
{\raggedright $^\dagger$On ImageNet, the Linear Probe and CLIP-score train with AdamW instead of L-BFGS, using WD 0, patience 15 epochs, and early stopping on validation ACC with cross-entropy breaking ties. Linear Probe: LR $10^{-4}$, BS 16,384, 10 to 200 epochs. CLIP-score: LR $3{\times}10^{-4}$, BS 2,048, 10 to 300 epochs.\par}
\end{table*}

\begin{table*}[!t]
\centering
\scriptsize
\renewcommand{\arraystretch}{0.94}
\setlength{\tabcolsep}{3pt}
\caption{\textbf{Full training settings with CLIP ViT-L/14 on the eight datasets with concept annotations (D11--D18).} Rows and columns are read as in Table~\ref{tab:app:hyper:d1}. The rows give the numbers of concepts and prototypes, concept thresholds, learning rates, regularization and loss weights, and stopping rules; NAB-specific baseline settings are given below. The table continues on the next page. All keep every concept of the class in the bank. PGCM and EA-CBM require region masks for training and therefore run only on the five datasets with concept-region masks (D14--D18).}\label{tab:app:hyper:d2}
\begin{tabularx}{\textwidth}{ll*{8}{>{\centering\arraybackslash}X}}
\toprule
\textbf{Method} & \textbf{Parameter} & \textbf{CUB200} & \textbf{Derm7pt} & \textbf{WBCAtt} & \textbf{CelebA} & \textbf{MonuMAI} & \textbf{PACO-LVIS} & \textbf{Pascal-Part} & \textbf{NAB} \\
\midrule
\multirow{3}{*}{\textbf{Linear Probe}} & Solver & L-BFGS & L-BFGS & L-BFGS & L-BFGS & L-BFGS & L-BFGS & L-BFGS & AdamW$^\dagger$ \\
 & C & 1 & 1 & 1 & 0.01 & 1 & 0.01 & 0.01 & -- \\
 & Max iterations & 10,000 & 10,000 & 10,000 & 10,000 & 10,000 & 10,000 & 10,000 & -- \\
\midrule
\multirow{4}{*}{\textbf{CLIP-score}} & Solver & L-BFGS & L-BFGS & L-BFGS & L-BFGS & L-BFGS & L-BFGS & L-BFGS & AdamW$^\dagger$ \\
 & Concepts & 312 & 19 & 31 & 38 & 15 & 133 & 34 & 3,580 \\
 & C & 100 & $10^{6}$ & 10,000 & 10,000 & 100 & 100 & 10,000 & -- \\
 & Max iterations & 5,000 & 10,000 & 5,000 & 5,000 & 5,000 & 10,000 & 5,000 & -- \\
\midrule
\multirow{5}{*}{\textbf{LaBo}} & Concepts per class & 50 & 50 & 50 & 50 & 50 & 50 & 50 & 50 \\
 & LR & $4{\times}10^{-3}$ & 0.02 & $5{\times}10^{-3}$ & $10^{-3}$ & $10^{-3}$ & $5{\times}10^{-5}$ & $2{\times}10^{-4}$ & $5{\times}10^{-5}$ \\
 & Patience (checks) & 300 & 300 & 300 & 300 & 300 & 300 & 300 & 300 \\
 & Max epochs & 50,000 & 50,000 & 50,000 & 50,000 & 50,000 & 50,000 & 50,000 & 50,000 \\
 & Optimizer & Adam & Adam & Adam & Adam & Adam & Adam & Adam & Adam \\
\midrule
\multirow{5}{*}{\textbf{LF-CBM}} & CBL LR & $10^{-3}$ & $5{\times}10^{-4}$ & $10^{-3}$ & $10^{-3}$ & $10^{-3}$ & $10^{-3}$ & $10^{-3}$ & $10^{-3}$ \\
 & Head $\lambda$ & $2{\times}10^{-6}$ & $2{\times}10^{-6}$ & $10^{-3}$ & $2{\times}10^{-4}$ & $2{\times}10^{-6}$ & $2{\times}10^{-4}$ & $5{\times}10^{-5}$ & $2{\times}10^{-6}$ \\
 & CBL max steps & 5,000 & 10,000 & 5,000 & 5,000 & 5,000 & 5,000 & 5,000 & 1,000 \\
 & Head max iterations & 15,000 & 15,000 & 15,000 & 15,000 & 15,000 & 15,000 & 15,000 & 750 \\
 & Head solver & SAGA & SAGA & SAGA & SAGA & SAGA & SAGA & SAGA & SAGA \\
\midrule
\multirow{5}{*}{\textbf{LM4CV}} & Concepts & 312 & 19 & 31 & 38 & 15 & 133 & 34 & 3,580 \\
 & Head LR & 0.03 & 0.1 & 0.3 & 0.01 & 0.01 & 0.01 & 0.01 & 0.01 \\
 & Head WD & $10^{-3}$ & $10^{-3}$ & $10^{-4}$ & 0 & 0 & 0 & 0 & 0 \\
 & Head max epochs & 5,000 & 5,000 & 5,000 & 5,000 & 5,000 & 5,000 & 5,000 & 5,000 \\
 & Head solver & Adam & AdamW & Adam & Adam & Adam & Adam & Adam & Adam \\
\midrule
\multirow{6}{*}{\textbf{V2C-CBM}} & Concepts per class & 50 & all & all & all & all & all & all & all \\
 & LR & $5{\times}10^{-5}$ & $2{\times}10^{-3}$ & $10^{-3}$ & $5{\times}10^{-5}$ & $2{\times}10^{-3}$ & $5{\times}10^{-5}$ & $10^{-4}$ & $5{\times}10^{-5}$ \\
 & Patience (checks) & off & 200 & 200 & 200 & 200 & 200 & 200 & 200 \\
 & Max epochs & 5,000 & 30,000 & 30,000 & 30,000 & 30,000 & 30,000 & 30,000 & 30,000 \\
 & Min epochs & -- & 1,000 & 1,000 & 1,000 & 1,000 & 1,000 & 1,000 & 3,000 \\
 & Optimizer & Adam & Adam & Adam & Adam & Adam & Adam & Adam & Adam \\
\midrule
\multirow{8}{*}{\textbf{VLG-CBM}} & Confidence threshold & 0.15 & 0.05 & 0.15 & 0.15 & 0.15 & 0.15 & 0.15 & 0.15 \\
 & CBL LR & $5{\times}10^{-4}$ & $10^{-4}$ & $5{\times}10^{-4}$ & $5{\times}10^{-4}$ & $5{\times}10^{-4}$ & $5{\times}10^{-4}$ & $5{\times}10^{-4}$ & $5{\times}10^{-4}$ \\
 & CBL patience (epochs) & 25 & 25 & 25 & 25 & 25 & 25 & 25 & 25 \\
 & Head $\lambda$ & $2{\times}10^{-4}$ & $2{\times}10^{-4}$ & $10^{-3}$ & $2{\times}10^{-4}$ & $10^{-3}$ & $5{\times}10^{-5}$ & $10^{-3}$ & $2{\times}10^{-6}$ \\
 & CBL crop prob. & 0.5 & 0 & 0 & 0 & 0 & 0 & 0 & 0 \\
 & CBL max epochs & 300 & 300 & 300 & 300 & 300 & 300 & 300 & 300 \\
 & CBL optimizer & Adam & Adam & Adam & Adam & Adam & Adam & Adam & Adam \\
 & Head max iterations & 4,000 & 50,000 & 15,000 & 5,054 & 15,000 & 9,692 & 15,000 & 751 \\
\midrule
\multirow{7}{*}{\textbf{PS-CBM}} & Confidence threshold & 0.2 & 0.2 & 0.2 & 0.15 & 0.15 & 0.2 & 0.15 & 0.15 \\
 & Independence K & 50 & 50 & 50 & 10 & 5 & 50 & 10 & 10 \\
 & Merge threshold & 0.999925 & 0.999941 & 0.999996 & 0.9996 & 0.9996 & 0.999911 & 0.9996 & 0.999983 \\
 & Head $\lambda$ & $2{\times}10^{-4}$ & $2{\times}10^{-4}$ & $10^{-3}$ & $5{\times}10^{-5}$ & $10^{-3}$ & $5{\times}10^{-5}$ & $10^{-3}$ & $2{\times}10^{-6}$ \\
 & CBL max steps & $3{\times}10^{5}$ & $3{\times}10^{5}$ & $3{\times}10^{5}$ & $3{\times}10^{5}$ & $3{\times}10^{5}$ & $3{\times}10^{5}$ & $3{\times}10^{5}$ & $3{\times}10^{5}$ \\
 & Head max iterations & 15,000 & 15,000 & 15,000 & 5,000 & 15,000 & 10,000 & 15,000 & 750 \\
 & Head solver & SAGA & SAGA & SAGA & SAGA & SAGA & SAGA & SAGA & SAGA \\
\midrule
\multirow{7}{*}{\textbf{FCBM}} & CBL LR & $10^{-3}$ & $3{\times}10^{-3}$ & $10^{-3}$ & $3{\times}10^{-3}$ & $3{\times}10^{-3}$ & $10^{-3}$ & $10^{-3}$ & $10^{-3}$ \\
 & CBL patience (checks) & 5 & 5 & 20 & 5 & 5 & 20 & 5 & 5 \\
 & Head activation budget & 312 & 19 & 31 & 38 & 15 & 133 & 34 & 30 \\
 & Head LR & $10^{-3}$ & 0.01 & 0.01 & $3{\times}10^{-3}$ & $3{\times}10^{-3}$ & $10^{-3}$ & $10^{-3}$ & $10^{-3}$ \\
 & Head WD & 0 & $10^{-5}$ & $10^{-4}$ & 0 & 0 & 0 & 0 & 0 \\
 & CBL max epochs & 5,000 & 5,000 & 8,000 & 5,000 & 5,000 & 5,000 & 5,000 & 5,000 \\
 & Head max epochs & 12,000 & 5,000 & 5,000 & 24,000 & 12,000 & 12,000 & 12,000 & 5,000 \\
\midrule
\multirow{5}{*}{\textbf{CBM-Suite}} & Head distillation weight & 0.5 & 0.5 & 0.5 & 0.5 & 0.5 & 0.5 & 0.5 & 0.5 \\
 & Head $\lambda$ & $10^{-4}$ & $10^{-4}$ & $10^{-4}$ & $10^{-4}$ & $10^{-4}$ & $10^{-4}$ & $10^{-4}$ & $10^{-4}$ \\
 & CBL max steps & 1,000 & 1,000 & 1,000 & 1,000 & 1,000 & 1,000 & 1,000 & 1,000 \\
 & Head max epochs & 100 & 100 & 100 & 100 & 100 & 100 & 100 & 100 \\
 & Teacher max epochs & 100 & 100 & 100 & 100 & 100 & 100 & 100 & 100 \\
\midrule
\multirow{5}{*}{\textbf{Seq-CBM}} & Patience (epochs) & 100 & 100 & 100 & 100 & 100 & 100 & 100 & 100 \\
 & CBL LR & 0.01 & 0.01 & 0.3 & 0.3 & 0.1 & 0.01 & 0.1 & 0.01 \\
 & Head LR & $10^{-3}$ & $10^{-3}$ & $10^{-3}$ & $10^{-3}$ & $10^{-3}$ & $10^{-3}$ & $10^{-3}$ & $10^{-3}$ \\
 & Max epochs & 1,000 & 1,000 & 2,000 & 3,000 & 3,000 & 1,000 & 3,000 & 1,000 \\
 & Optimizer & SGD & SGD & SGD & SGD & SGD & SGD & SGD & SGD \\
\bottomrule
\end{tabularx}\par\vspace{2pt}
{\raggedright $^\dagger$On NAB, both baselines are trained with AdamW instead of L-BFGS, using BS 16,384, at most 10,000 epochs, WD $10^{-4}$, patience 300 epochs, and early stopping on validation ACC. The LR is $10^{-4}$ for the Linear Probe and $3{\times}10^{-3}$ for CLIP-score.\par}
\end{table*}

\begin{table*}[!t]
\centering
\scriptsize
\renewcommand{\arraystretch}{1.0}
\setlength{\tabcolsep}{3pt}
\begin{tabularx}{\textwidth}{ll*{8}{>{\centering\arraybackslash}X}}
\multicolumn{10}{c}{\footnotesize TABLE \ref*{tab:app:hyper:d2} \textbf{Continued from previous page.}}\\
\toprule
\textbf{Method} & \textbf{Parameter} & \textbf{CUB200} & \textbf{Derm7pt} & \textbf{WBCAtt} & \textbf{CelebA} & \textbf{MonuMAI} & \textbf{PACO-LVIS} & \textbf{Pascal-Part} & \textbf{NAB} \\
\midrule
\multirow{5}{*}{\textbf{Joint CBM}} & Concept loss weight & 1 & 10 & 10 & 1 & 5 & 1 & 1 & 1 \\
 & LR & 0.01 & 0.01 & 0.01 & 0.01 & 0.01 & 0.01 & 0.01 & 0.01 \\
 & Patience (checks) & 15 & 15 & 15 & 15 & 15 & 15 & 15 & 15 \\
 & Max epochs & 150 & 150 & 150 & 150 & 150 & 150 & 150 & 150 \\
 & Optimizer & SGD & SGD & SGD & SGD & SGD & SGD & SGD & SGD \\
\midrule
\multirow{5}{*}{\textbf{PCBM}} & CAV C & 0.1 & 0.1 & 0.1 & 0.01 & 0.01 & 0.1 & 0.1 & 0.1 \\
 & Head LR & $5{\times}10^{-3}$ & $3{\times}10^{-3}$ & $3{\times}10^{-3}$ & $3{\times}10^{-3}$ & $3{\times}10^{-3}$ & $3{\times}10^{-3}$ & $3{\times}10^{-3}$ & $3{\times}10^{-4}$ \\
 & Head WD & $10^{-4}$ & $10^{-4}$ & $10^{-4}$ & $10^{-4}$ & $10^{-4}$ & $10^{-4}$ & $10^{-4}$ & $10^{-4}$ \\
 & Head max epochs & 1,600 & 5,000 & 5,000 & 5,000 & 5,000 & 1,200 & 5,000 & 600 \\
 & Head solver & AdamW & AdamW & AdamW & AdamW & AdamW & AdamW & AdamW & AdamW \\
\midrule
\multirow{5}{*}{\textbf{Min-CBM}} & Concept loss weight $\beta$ & $3{\times}10^{-3}$ & 0.1 & 0.1 & 0.03 & 0.03 & 0.1 & 0.1 & 0.1 \\
 & Concept loss weight $\gamma$ & 0.0375 & 0.05 & 0.05 & 0.015 & 0.015 & 0.05 & 0.05 & 0.05 \\
 & LR & 0.01 & 0.01 & 0.01 & 0.01 & 0.01 & 0.01 & 0.01 & 0.01 \\
 & Max epochs & 250 & 250 & 250 & 250 & 250 & 250 & 250 & 250 \\
 & Optimizer & SGD & SGD & SGD & SGD & SGD & SGD & SGD & SGD \\
\midrule
\multirow{5}{*}{\textbf{SL-CBM}} & Concept loss weight & 10 & 10 & 10,000 & 1 & 1 & 100 & 1 & 1 \\
 & Entropy loss weight & 0 & 5 & 5 & 0 & 0 & 0 & 0 & 1 \\
 & LR & $3{\times}10^{-4}$ & $3{\times}10^{-4}$ & $3{\times}10^{-4}$ & $3{\times}10^{-4}$ & $3{\times}10^{-4}$ & $3{\times}10^{-4}$ & $3{\times}10^{-4}$ & $10^{-4}$ \\
 & Patience (epochs) & 24 & 72 & 20 & 20 & 20 & 20 & 20 & 20 \\
 & Max epochs & 180 & 600 & 300 & 300 & 300 & 300 & 300 & 180 \\
\midrule
\multirow{4}{*}{\textbf{ProtoCBM}} & Prototypes per class & 10 & 10 & 10 & 10 & 10 & 10 & 10 & 10 \\
 & Head max epochs & 10 & 10 & 10 & 10 & 10 & 10 & 10 & 10 \\
 & Joint max epochs & 3 & 3 & 3 & 3 & 3 & 3 & 3 & 3 \\
 & Warm-up max epochs & 5 & 5 & 5 & 5 & 5 & 5 & 5 & 5 \\
\midrule
\multirow{5}{*}{\textbf{PGCM}} & Prototypes & -- & -- & -- & 120 & 120 & 266 & 120 & 120 \\
 & Slots & -- & -- & -- & 36 & 15 & 133 & 34 & 3,580 \\
 & Joint LR & -- & -- & -- & $10^{-3}$ & $10^{-3}$ & $10^{-3}$ & $10^{-3}$ & $10^{-3}$ \\
 & Joint max epochs & -- & -- & -- & 400 & 400 & 400 & 400 & 30 \\
 & Segmenter max epochs & -- & -- & -- & 100 & 100 & 100 & 100 & 100 \\
\midrule
\multirow{9}{*}{\textbf{EA-CBM}} & Backbone LR & -- & -- & -- & $2{\times}10^{-5}$ & $2{\times}10^{-5}$ & $2{\times}10^{-5}$ & $2{\times}10^{-5}$ & $2{\times}10^{-5}$ \\
 & CBL LR & -- & -- & -- & $3{\times}10^{-3}$ & $3{\times}10^{-3}$ & $3{\times}10^{-3}$ & $3{\times}10^{-3}$ & $3{\times}10^{-3}$ \\
 & CBL patience (epochs) & -- & -- & -- & 10 & 10 & 10 & 10 & 10 \\
 & Head LR & -- & -- & -- & $3{\times}10^{-3}$ & $3{\times}10^{-3}$ & $3{\times}10^{-3}$ & $3{\times}10^{-3}$ & $3{\times}10^{-3}$ \\
 & Head WD & -- & -- & -- & 0.1 & 0 & 0.1 & 0.1 & $10^{-4}$ \\
 & CBL max epochs & -- & -- & -- & 48 & 48 & 48 & 48 & 48 \\
 & CBL optimizer & -- & -- & -- & AdamW & AdamW & AdamW & AdamW & AdamW \\
 & Head CV folds & -- & -- & -- & 5 & 5 & 5 & 5 & 5 \\
 & Head steps & -- & -- & -- & 4,525 & 4,525 & 4,525 & 4,525 & 5,800 \\
\bottomrule
\end{tabularx}
\end{table*}

\begin{table}[!t]
\centering
\small
\setlength{\tabcolsep}{3pt}
\renewcommand{\arraystretch}{1.1}
\caption{\textbf{Method ranking agreement between CLIP ViT-L/14 and RN50.} Spearman's \(\rho\) measures agreement between the method rankings under the two backbones (higher is better), averaged over the datasets on which each metric is computed for both backbones.}
\label{tab:app:backbone}
\vspace{-0.5em}
\resizebox{\linewidth}{!}{%
\begin{tabular}{llr}
\toprule
\textbf{Dimension} & \textbf{Metric} & \(\boldsymbol{\rho}\uparrow\) \\
\midrule
\rowcolor{black!6} & Classification Accuracy (ACC) & 0.77 \\
\rowcolor{black!6} \multirow{-2}{*}{\textbf{Accuracy}} & Macro-F1 (F1) & 0.77 \\
\midrule
\multirow{2}{*}{\textbf{Efficiency}} & Concept-Efficient Accuracy (CEA) & 0.87 \\
 & Number of Contributing Concepts (NCC) & 0.95 \\
\midrule
\rowcolor{black!6} & Goodness of Concepts (GoC$_{\mathrm{TA}}$) & 0.77 \\
\rowcolor{black!6} \multirow{-2}{*}{\textbf{Selectivity}} & Goodness of Concepts (GoC$_{\mathrm{TS}}$) & 0.74 \\
\midrule
\multirow{2}{*}{\textbf{Concept Prediction}} & Concept Mean Average Precision (C-mAP) & 0.78 \\
 & Concept AUROC (C-AUROC) & 0.76 \\
\midrule
\rowcolor{black!6} \multirow{1}{*}{\textbf{Erasure}} & Concept Erasure Specificity (CES-P) & 0.70 \\
\midrule
\multirow{2}{*}{\textbf{Localization}} & Concept Trustworthiness Score (CTS) & 0.41 \\
 & Area-Calibrated Relevance Concentration (ACRC) & 0.42 \\
\bottomrule
\end{tabular}}
\end{table}

\section{Results with CLIP RN50}
\label{sec:appendix:rn50}

We repeat Tasks~1--3 with CLIP RN50, evaluating each method on the same datasets as with CLIP ViT-L/14. 
To assess the effect of the backbone, we compare the RN50 method rankings with the ViT-L/14 rankings in Section~\ref{sec:expt:ranking}. 
This preprint reports the RN50 method rankings and their agreement with ViT-L/14. The complete per-dataset RN50 scores for each metric are not included.

\paragraph{Evaluation Protocol}
Switching from ViT-L/14 to RN50 increases the global image-feature dimension from 768 to 1,024 and reduces the final spatial grid from \(16\times16\) tokens to \(7\times7\) cells. 
In the RN50 experiments, we use the final ResNet stage as the counterpart to the final ViT-L/14 transformer block. ProtoCBM and EA-CBM fine-tune this stage, while SL-CBM and PGCM compute concept responses from its output feature map. 
For the remaining concept-producing methods, we use this feature map as the attribution layer for Grad-CAM on each concept response, as in Section~\ref{sec:expt:setup}.

\begin{figure*}[!t]
\centering
\includegraphics[width=0.98\textwidth]{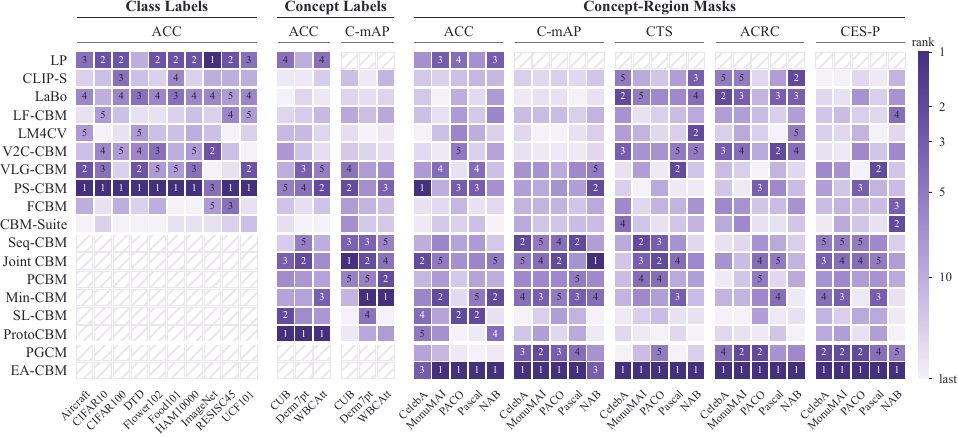}
\vspace{-0.75em}
\caption{\textbf{Rankings of 18 methods by dataset and metric with CLIP RN50.}
Each column ranks eligible methods (1 is best). Darker cells indicate better ranks, with ranks 1--5 numbered.
The 10 datasets with class labels alone report ACC, the 3 with concept labels add C-mAP, and the 5 with region masks further add CTS, ACRC, and CES-P.
Hatching marks ineligible comparisons. Linear Probe has no concept responses; annotation-based CBMs require concept labels.}
\label{fig:app:ranking_rn50}
\vspace{-0.25em}
\end{figure*}

\paragraph{Method Rankings}
Figure~\ref{fig:app:ranking_rn50} shows the RN50 method rankings in the same layout used for ViT-L/14 in Figure~\ref{fig:ranking}. 
For each metric, we compute one Spearman correlation (\(\rho\)) per applicable dataset by comparing how the two backbones rank the same eligible methods. 
Table~\ref{tab:app:backbone} reports the average of these dataset-level correlations for each metric.

Switching from ViT-L/14 to RN50 lowers ACC by 7.6 percentage points on average, with similar declines across method groups. 
The two backbones yield broadly consistent rankings for accuracy, bottleneck efficiency, vocabulary selectivity, concept prediction, and pooled erasure specificity (mean \(\rho\geq0.70\) for each metric). 
For ACC, C-mAP, and CES-P, the leading method groups remain the same under both backbones. Localization rankings show less agreement (mean \(\rho=0.41\) for CTS and \(0.42\) for ACRC). 
Region-supervised methods still lead on both localization metrics, but the relative order of the other methods changes between backbones.

\begin{table*}[!t]
\centering
\scriptsize
\setlength{\tabcolsep}{5pt}
\setlength{\aboverulesep}{0pt}\setlength{\belowrulesep}{0pt}
\renewcommand{\arraystretch}{1.2}
\caption{\textbf{CTS and ACRC by target size with CLIP ViT-L/14 and RN50.} Target size is the mask area in cells of the RN50 \(7\times7\) feature map, the coarser of the two grids; a cell covers \(32\times32\) pixels of the \(224\times224\) input. Each entry is the metric on the region-concept pairs of one size group, averaged over three runs and the five region datasets; higher is better for both metrics. Methods are grouped by training signal (Section~\ref{sec:expt:setup}), with frozen image--text similarity separated from learned mapping. RN50 entries are blue above and purple below the ViT-L/14 value, darker for larger changes.}
\label{tab:app:acrc_size}
\vspace{-0.5em}
\resizebox{\linewidth}{!}{%
\begin{tabular}{ll rr rr rr rr rr rr}
\toprule
\multirow{3}{*}{\textbf{Family}} & \multirow{3}{*}{\textbf{Method}} & \multicolumn{6}{c}{\textbf{CTS $\uparrow$}} & \multicolumn{6}{c}{\textbf{ACRC $\uparrow$}} \\
\cmidrule(lr){3-8}\cmidrule(l){9-14}
 & & \multicolumn{2}{c}{$<$1 cell} & \multicolumn{2}{c}{1--4 cells} & \multicolumn{2}{c}{$>$4 cells} & \multicolumn{2}{c}{$<$1 cell} & \multicolumn{2}{c}{1--4 cells} & \multicolumn{2}{c}{$>$4 cells} \\
\cmidrule(lr){3-4}\cmidrule(l){5-6}\cmidrule(l){7-8}\cmidrule(l){9-10}\cmidrule(l){11-12}\cmidrule(l){13-14}
 & & ViT & RN50 & ViT & RN50 & ViT & RN50 & ViT & RN50 & ViT & RN50 & ViT & RN50 \\
\midrule
\multirow{4}{*}{\begin{tabular}[c]{@{}l@{}}\textbf{Frozen}\\\textbf{Image--Text}\\\textbf{Similarity}\end{tabular}} & CLIP-score & 0.588 & \cellcolor{LinkPurple!27}0.520 & 0.716 & \cellcolor{LinkPurple!25}0.655 & 0.838 & \cellcolor{LinkPurple!26}0.773 & 0.025 & \cellcolor{LinkPurple!8}0.024 & 0.072 & \cellcolor{LinkBlue!12}0.085 & 0.131 & \cellcolor{LinkBlue!17}0.165 \\
 & LaBo & 0.517 & \cellcolor{LinkBlue!24}0.574 & 0.645 & \cellcolor{LinkBlue!20}0.687 & 0.804 & \cellcolor{LinkPurple!9}0.802 & 0.015 & \cellcolor{LinkBlue!13}0.033 & 0.041 & \cellcolor{LinkBlue!26}0.106 & 0.074 & \cellcolor{LinkBlue!50}0.227 \\
 & LM4CV & 0.539 & \cellcolor{LinkBlue!9}0.543 & 0.676 & \cellcolor{LinkPurple!15}0.651 & 0.826 & \cellcolor{LinkPurple!24}0.769 & 0.023 & \cellcolor{LinkPurple!10}0.015 & 0.055 & \cellcolor{LinkBlue!8}0.056 & 0.097 & \cellcolor{LinkBlue!12}0.111 \\
 & V2C-CBM & 0.517 & \cellcolor{LinkBlue!23}0.570 & 0.646 & \cellcolor{LinkBlue!18}0.684 & 0.804 & \cellcolor{LinkPurple!9}0.801 & 0.015 & \cellcolor{LinkBlue!13}0.033 & 0.041 & \cellcolor{LinkBlue!26}0.106 & 0.074 & \cellcolor{LinkBlue!50}0.227 \\
\midrule
\multirow{3}{*}{\begin{tabular}[c]{@{}l@{}}\textbf{Learned}\\\textbf{Mapping}\end{tabular}} & LF-CBM & 0.570 & \cellcolor{LinkPurple!37}0.466 & 0.706 & \cellcolor{LinkPurple!40}0.588 & 0.842 & \cellcolor{LinkPurple!31}0.757 & 0.025 & \cellcolor{LinkPurple!11}0.015 & 0.075 & \cellcolor{LinkPurple!12}0.061 & 0.149 & \cellcolor{LinkPurple!12}0.135 \\
 & FCBM & 0.591 & \cellcolor{LinkPurple!41}0.471 & 0.715 & \cellcolor{LinkPurple!39}0.603 & 0.836 & \cellcolor{LinkPurple!23}0.781 & 0.026 & \cellcolor{LinkPurple!11}0.015 & 0.074 & \cellcolor{LinkPurple!10}0.065 & 0.137 & \cellcolor{LinkBlue!10}0.143 \\
 & CBM-Suite & 0.582 & \cellcolor{LinkPurple!37}0.475 & 0.716 & \cellcolor{LinkPurple!38}0.605 & 0.855 & \cellcolor{LinkPurple!40}0.739 & 0.032 & \cellcolor{LinkPurple!13}0.014 & 0.092 & \cellcolor{LinkPurple!18}0.057 & 0.191 & \cellcolor{LinkPurple!31}0.107 \\
\midrule
\multirow{6}{*}{\begin{tabular}[c]{@{}l@{}}\textbf{Per-Image}\\\textbf{Concept}\\\textbf{Targets}\end{tabular}} & VLG-CBM & 0.473 & \cellcolor{LinkPurple!14}0.451 & 0.575 & \cellcolor{LinkPurple!8}0.574 & 0.664 & \cellcolor{LinkBlue!10}0.672 & 0.016 & \cellcolor{LinkPurple!9}0.014 & 0.061 & \cellcolor{LinkPurple!12}0.046 & 0.102 & \cellcolor{LinkPurple!16}0.073 \\
 & PS-CBM & 0.454 & \cellcolor{LinkPurple!22}0.402 & 0.569 & \cellcolor{LinkPurple!32}0.483 & 0.708 & \cellcolor{LinkPurple!31}0.624 & 0.021 & \cellcolor{LinkPurple!10}0.013 & 0.073 & \cellcolor{LinkPurple!16}0.044 & 0.146 & \cellcolor{LinkPurple!15}0.119 \\
 & Seq-CBM & 0.579 & \cellcolor{LinkPurple!26}0.513 & 0.660 & \cellcolor{LinkBlue!9}0.665 & 0.800 & \cellcolor{LinkBlue!9}0.802 & 0.020 & \cellcolor{LinkPurple!11}0.009 & 0.085 & \cellcolor{LinkPurple!19}0.044 & 0.205 & \cellcolor{LinkPurple!33}0.114 \\
 & Joint CBM & 0.567 & \cellcolor{LinkPurple!14}0.545 & 0.667 & \cellcolor{LinkBlue!12}0.680 & 0.808 & \cellcolor{LinkBlue!9}0.812 & 0.023 & \cellcolor{LinkPurple!10}0.014 & 0.085 & \cellcolor{LinkPurple!17}0.053 & 0.181 & \cellcolor{LinkPurple!15}0.154 \\
 & PCBM & 0.529 & \cellcolor{LinkPurple!15}0.503 & 0.639 & \cellcolor{LinkBlue!16}0.669 & 0.781 & \cellcolor{LinkBlue!13}0.801 & 0.015 & \cellcolor{LinkPurple!9}0.011 & 0.065 & \cellcolor{LinkPurple!12}0.051 & 0.164 & \cellcolor{LinkPurple!18}0.126 \\
 & Min-CBM & 0.491 & \cellcolor{LinkBlue!13}0.508 & 0.598 & \cellcolor{LinkBlue!19}0.638 & 0.755 & \cellcolor{LinkBlue!16}0.784 & 0.020 & \cellcolor{LinkPurple!10}0.013 & 0.067 & \cellcolor{LinkPurple!12}0.052 & 0.156 & \cellcolor{LinkPurple!16}0.127 \\
\midrule
\multirow{2}{*}{\begin{tabular}[c]{@{}l@{}}\textbf{Patch Pooling}\\\textbf{and Prototypes}\end{tabular}} & SL-CBM & 0.297 & \cellcolor{LinkBlue!23}0.351 & 0.467 & \cellcolor{LinkBlue!15}0.493 & 0.675 & \cellcolor{LinkPurple!10}0.667 & 0.006 & \cellcolor{LinkPurple!8}0.005 & 0.018 & \cellcolor{LinkBlue!8}0.019 & 0.033 & \cellcolor{LinkBlue!12}0.047 \\
 & ProtoCBM & 0.394 & \cellcolor{LinkPurple!23}0.340 & 0.510 & \cellcolor{LinkPurple!37}0.403 & 0.680 & \cellcolor{LinkPurple!45}0.547 & 0.031 & \cellcolor{LinkPurple!13}0.012 & 0.056 & \cellcolor{LinkPurple!15}0.031 & 0.076 & \cellcolor{LinkPurple!18}0.041 \\
\midrule
\multirow{2}{*}{\begin{tabular}[c]{@{}l@{}}\textbf{Region}\\\textbf{Supervision}\end{tabular}} & PGCM & 0.455 & \cellcolor{LinkPurple!17}0.424 & 0.529 & \cellcolor{LinkPurple!15}0.504 & 0.586 & \cellcolor{LinkBlue!14}0.608 & 0.130 & \cellcolor{LinkPurple!32}0.041 & 0.275 & \cellcolor{LinkPurple!38}0.165 & 0.291 & \cellcolor{LinkPurple!28}0.219 \\
 & EA-CBM & 0.860 & \cellcolor{LinkPurple!15}0.834 & 0.936 & \cellcolor{LinkPurple!14}0.915 & 0.965 & \cellcolor{LinkPurple!12}0.950 & 0.130 & \cellcolor{LinkPurple!20}0.085 & 0.299 & \cellcolor{LinkPurple!18}0.263 & 0.535 & \cellcolor{LinkBlue!11}0.547 \\
\bottomrule
\end{tabular}}
\vspace{-0.25em}
\end{table*}

\paragraph{Spatial Resolution and Target Size}
At \(224\times224\) input resolution, one RN50 cell spans \(32\times32\) pixels, about five times the area of a ViT-L/14 token. 
Many annotated parts occupy less than one RN50 cell, limiting how precisely the attribution map can separate them from their surroundings. 
Table~\ref{tab:app:acrc_size} therefore compares CTS and ACRC by target area in RN50 cells. 
CTS is less sensitive to target size because its \(90\times90\)-pixel box around the attribution peak spans nearly three cells per side.

For targets smaller than one cell, region-supervised methods concentrate attribution on ViT-L/14 and show the largest ACRC declines with RN50. 
For targets larger than four cells, ACRC increases for methods using frozen image-text similarities and decreases for methods trained on per-image concept targets. 
Differences in the proportion of small and large targets help explain why method rankings change differently across datasets.

\end{document}